\documentclass{article} 
\usepackage{iclr2027_conference,times}

\usepackage{amsmath,amsfonts,bm}

\def\eqref#1{equation~\ref{#1}}

\def\1{\bm{1}}

\DeclareMathAlphabet{\mathsfit}{\encodingdefault}{\sfdefault}{m}{sl}
\SetMathAlphabet{\mathsfit}{bold}{\encodingdefault}{\sfdefault}{bx}{n}

\usepackage{enumitem}
\setlist[itemize]{noitemsep}
\usepackage[utf8]{inputenc}
\usepackage[T1]{fontenc}
\usepackage{hyperref}
\usepackage{url}
\usepackage{booktabs}
\usepackage{amsfonts}
\usepackage{amsmath}
\usepackage{amssymb}
\usepackage{nicefrac}
\usepackage{microtype}
\usepackage{xcolor}
\usepackage{graphicx}
\graphicspath{{figure/}}
\usepackage{subcaption}
\usepackage{multirow}
\usepackage{colortbl}
\usepackage{url}
\usepackage[capitalize,noabbrev]{cleveref}

\makeatletter
\def\@Alph#1{%
  \ifcase#1\or A\or B\or C\or D\or E\or F\or G\or H\or I\or J\or K\or L\or M%
  \or N\or O\or P\or Q\or R\or S\or T\or U\or V\or W\or X\or Y\or Z%
  \or AA\or AB\or AC\or AD\or AE\or AF\or AG\or AH\or AI\or AJ\or AK\or AL%
  \or AM\or AN\or AO\or AP\or AQ\or AR\or AS\or AT\or AU\or AV\or AW\or AX%
  \or AY\or AZ\else\@ctrerr\fi}
\makeatother

\title{Linguistic Cartography:\\Metric Spatial and Hierarchical Platial \\Representations in Language Models}

\author{Yiwei Zhang$^{1}$, Zhangyu Wang$^{2}$, Song Gao$^{1,3}$ \\
$^{1}$Department of Computer Sciences, University of Wisconsin-Madison \\
$^{2}$School of Computing and Information Science, University of Maine\\
$^{3}$Department of Geography, University of Wisconsin-Madison\\
Email: \texttt{zhang2486@wisc.edu,zhangyu.wang@maine.edu,song.gao@wisc.edu} \\ Repository: \texttt{\url{https://github.com/GeoDS/ICLR_LinguisticCartography}}
}

\iclrfinalcopy 

\begin{document}

\maketitle
\begin{abstract}
Language models can encode where a place lies on the Earth's surface, but geographic representation is not only about the coordinate-based metric space. A city is also nested in a hierarchical platial structure: state/province, country, subregion and continent. We study how these two geographic forms coexist in the neural representations of language models. We build GPH-30K, a primary source of geographic hierarchy with 30,000 globally distributed populated places with both latitude/longitude information and a complete administrative path. This benchmark dataset supports metric spatial experiments and hierarchical platial experiments. On an open-weight Llama/Qwen model panel, coordinate probes recover latitude/longitude while hierarchy probes recover platial path from the same residual stream. Layer-wise parent-recovery maps show that the place hierarchy is not a single flat attribute: country-to-subregion relations emerge earlier, admin1-to-country relations peak late, and place-to-admin1 remains the hardest edge. Final-layer embedding geometry also varies by model family and generation: Qwen-2.5 models are consistently more spatial metric-leaning, whereas Llama and Qwen3 are closer to balanced or platial hierarchy-leaning, a family contrast well above a location-bootstrap noise floor. Finally, on a conflict diagnostic set HGCD where coordinate distance and administrative-tree distance make opposite predictions, smaller Qwen/Llama checkpoints are mostly spatial, while large Llama and Qwen-2.5 checkpoints can become mixed or platial. These results support a coexistence view of linguistic cartography: language models contain both continuous metric spatial representations and discrete hierarchical platial representations, which emerge at different depths, are linearly separable in both directions under concept erasure, and dominate geometry under different contexts. This work offers insights into the neural representations of our physical world in LLMs toward geospatial intelligence. 
\end{abstract}

\section{INTRODUCTION}
\label{sec:intro}
\begin{figure}[t]
\centering
\includegraphics[width=0.9\linewidth]{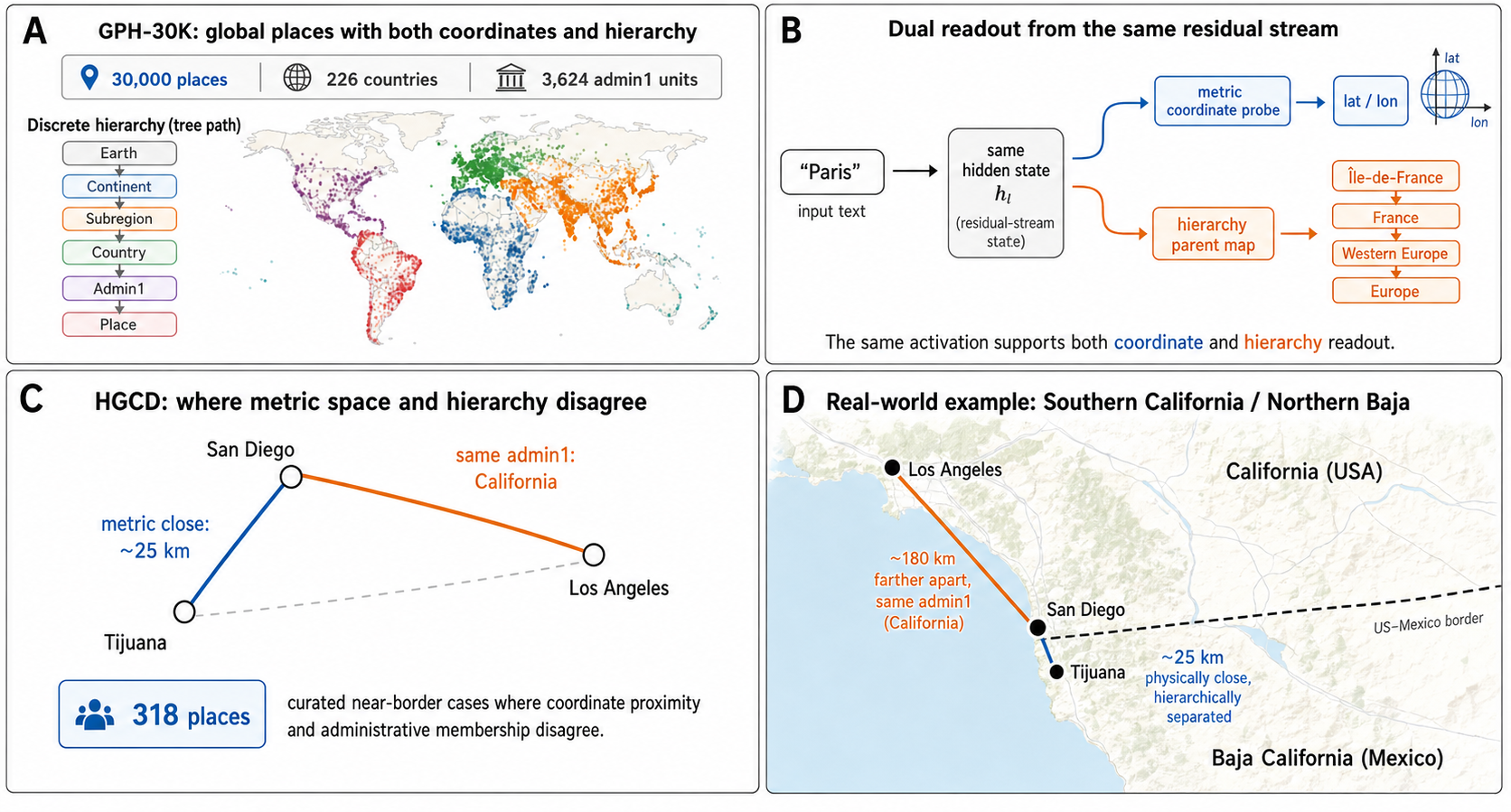}
\caption{\small \textbf{(A)} Overview of the GPH-30K dataset. \textbf{(B)} The same
residual-stream activation supports two readouts: a metric coordinate
probe for latitude/longitude and hierarchy parent maps for
admin1-to-continent structure. \textbf{(C)} HGCD isolates conflict
cases where metric proximity and administrative hierarchy disagree.
\textbf{(D)} The San Diego-Los Angeles--Tijuana- example makes the
conflict concrete: San Diego is physically closer to cross-border
Tijuana but administratively closer to Los Angeles.}
\label{fig:overview}
\end{figure}

A growing body of evidence suggests that language models trained
only on text develop coherent internal representations of the physical world they
describe \citep{huh2024position}. On geography in particular, linear probes recover
latitudes and longitudes from residual-stream activations with high
accuracy~\citep{gurnee2024language}, suggesting that language models carry
map-like metric information as a linear ``world model''. But geographic representation is not only about the metric space. A
place can be represented by coordinates, by linguistic co-occurrence patterns, by a regional hierarchy such as the "country--subregion--continent" label, or
by a prompt-specific answer format. These views often agree in
ordinary data, but they may disagree across borders and enclaves. We
investigate how language models represent both \emph{metric spatial} structures and
\emph{hierarchical platial} structures, when each representation becomes available internally, and
which one is emphasized when the two structures disagree.
The distinction between \emph{space} and \emph{place} roots in
geography \citep{tuan1977space,goodchild2011formalizing}; we use \emph{spatial} for the geodesic distance-based metric structure and
\emph{platial} for the place-based hierarchical structure~\citep{gao2022towards}. A metric
spatial representation organizes locations by coordinate proximity: e.g.,
San Diego (U.S.) and Tijuana (Mexico) are spatially close despite across the international border. A
hierarchical platial representation organizes the same place entities by
their membership relations: San Diego is part-of/within "California--United States--Northern America". An interesting platial reasoning arises: Place A is nearer to B than is C, if A and B are in the same higher-level place hierarchy but C is not~\citep{goodchild2015space}. Platial closeness doesn't necessarily indicate spatial proximity (such as the example of San Diego-Los Angeles-Tijuana in Figure~\ref{fig:overview}). Prior work shows that the metric spatial structure (coordinates) is linearly recoverable from
hidden states in language models \citep{gurnee2024language}. We ask two fundamental research questions: \textbf{Is the hierarchical platial structure also linearly recoverable from the same geographic entities? How do the spatial and platial structures coexist (if they do coexist) in large language models (LLMs)?}

Prior work shows that the hidden states in LLMs encode world structure and
recover geographic coordinates with linear probes, while geospatial NLP
studies document both geographic competence and systematic regional
distortions in model outputs
\citep{huh2024position,gurnee2024language,manvi2024geollm,manvi2024geobiased,fulman2024distortions,decoupes2025geographical,zhou2026geoprobe}.
GIScience and cognitive-map research, however, emphasize that geographic
knowledge is not purely metric: places are also organized by borders,
regions, topology, and part-whole hierarchies
\citep{tuan1977space,goodchild2011formalizing,stevens1978distortions,hirtle1985evidence,ji2025foundation}.
We connect these theoretical perspectives with linear probing, parent-retrieval maps,
and representational-similarity analyses to test whether metric spatial
and hierarchical platial neural representations coexist in the same residual stream of LLMs.
Appendix~\ref{sec:appendix_related} gives a detailed discussion of related literature.

Following the proposed questions, our research design consists of two parts. First, to verify whether LLMs recover the platial structure at the global scale,
we build a benchmark dataset GPH-30K from primary geospatial sources: 30,000 Globally distributed populated
Places nested under a Hierarchy of first-order administrative units (admin1), countries, United Nations
subregions, and continents. Because every record has both metric coordinates (latitude/longitude) and platial hierarchy labels, it enables us to test whether metric
coordinates and platial hierarchy labels are both linearly available across
different types of places rather than only in a small diagnostic set.
Second, we use HGCD (Hierarchical-Geospatial Conflict Diagnostic), a curated conflict location set where coordinate proximity and administrative membership deliberately disagree. For example, near-border place pairs that are physically close but hierarchically separated, to test which structure LLMs emphasize.


\textbf{This research offers four major contributions:}
\vspace{-0.5em}
\begin{itemize}
    \item We construct two complementary geographic benchmarks: GPH-30K, a 30,000-location global place hierarchy with coordinates and administrative paths, and HGCD, a conflict diagnostic set where metric proximity and administrative membership deliberately disagree.
    \item Metric spatial coordinates and hierarchical platial labels are both available at global scale in the same residual stream of language models.
    \item Hierarchy levels are not recovered uniformly: different tree edges in the place hierarchy emerge at different layer depths and require different linear ranks.
    \item When the metric spatial and the hierarchical platial structures disagree, different model series and model sizes show different preferences: smaller LLMs are mostly metric spatial on HGCD, while some large LLMs become mixed or platial. The target is therefore not a binary choice between ``metric spatial'' and ``hierarchical platial'' representations, but an account of how both structures coexist and shift across model series.
\end{itemize}
\vspace{-1em}



\section{METHODS}
\label{sec:hgcd}

\subsection{DATASETS: COVERAGE AND CONFLICT}

We build two complementary datasets. A broad-coverage dataset is
GPH-30K, a geographic place hierarchy set reconstructed from global populated-place records: GeoNames country/admin1 metadata,
Natural Earth admin metadata, and REST Countries regional metadata
\citep{geonames,naturalearth,restcountries}. It contains 30,000
locations with coordinates, admin1 labels, countries, United
Nations subregions, and continents, organized as the platial hierarchy:
\[
\text{Earth} \rightarrow \text{continent} \rightarrow
\text{subregion} \rightarrow \text{country} \rightarrow
\text{admin1} \rightarrow \text{place}.
\]
GPH-30K covers 226 countries and territories, 3,624 admin1 units, 24
subregions, and all six populated continents. We select from 68,277
eligible GeoNames populated places using a coverage-preserving
allocation: every represented country receives a minimum quota when
possible, additional examples follow a square-root country-size
allocation, and a soft maximum country share prevents a few large
countries from dominating the dataset. We also require globally
unique place names, valid coordinates, complete country/admin1
metadata, and complete continent/subregion labels. This construction
keeps the dataset large while making bare-prompt experiments
auditable and geographically balanced enough for place hierarchy probes.

HGCD is a spatial/platial conflict diagnostic dataset. It is a curated set of 178 well-documented place pairs
where metric space and administrative place predictions deliberately diverge: 95 international
twin cities, 24 enclave pairs (e.g., Baarle-Hertog in Belgium and Baarle-Nassau in the Netherlands),
23 divided domestic cities and 36 controls. HGCD spans 318
unique cities across 69 countries and all six populated continents.
We use GPH-30K to test whether both spatial/platial neural representations are available in different language models, and HGCD to ask what happens when they disagree.

\subsection{MODELS AND PROMPTS}

The broad-coverage experiments use open-weight Llama/Qwen
checkpoints, in total 15 models spanning family, generation, and scale: Qwen-2.5-0.5B, 1.5B, 3B, 7B, 14B, 32B, and 72B; Qwen3-4B, 8B, 14B,
and 32B; Llama-3.2-3B, Llama-3.1-8B, Llama-3.1-70B, and
Llama-2-70B \citep{touvron2023llama2,dubey2024llama3,qwen2025qwen25,yang2025qwen3}. This panel keeps the main GPH-30K claims in
language model families that are both widely used and recent. Additional
Pythia, OPT, and Mistral checkpoints are reported as external-family
robustness checks in Appendix~\ref{sec:appendix_external_gph}. The
main GPH-30K experiments use bare place-name prompts:
\texttt{"\{place\}"}. Hierarchy-edge recovery also uses parent-free
node prompts: a child node is represented by its own place name, not by a
template that includes its parent. The HGCD conflict diagnostic uses
the same bare-prompt place representation so that the disagreement test
measures hidden-state geometry rather than a prompt-specific output
format.

\subsection{CORE MEASUREMENTS}
\label{sec:methods}

We use three complementary measurements, each answering a different
question about a hidden state. \emph{Metric probes} ask whether
latitude and longitude are linearly decodable from the residual
stream of language models (a regression task). \emph{Hierarchy probes} ask whether parent labels in the
administrative place tree are linearly decodable from the same residuals (a classification task).
\emph{Linear hierarchy maps} ask whether a learned linear transformation can map a child-node place representation to its parent-node place representation (a retrieval task), so that nearest-neighbour
retrieval recovers the correct parent node? Finally,
\emph{distance-matrix statistics} address whether the geometry of the
embedding is shaped more by metric distance or by place hierarchical-tree
distance. We avoid making decoder-token readouts part of the main
evidence, because tokenization and unembedding-basis choices are not
needed for the hierarchy claim.


Let $\mathbf{D}_{\mathrm{emb}}^{(\ell)}$ denote the pairwise cosine
distance at layer $\ell$, $\mathbf{D}_{\mathrm{spatial}}$ the
log-geodesic distance matrix, and
$\mathbf{D}_{\mathrm{platial}}$ the
hierarchical-platial tree-path distance matrix. We report the platial/spatial alignment of LLMs' internal representations:
\begin{equation}
\begin{aligned}
\Delta r^{(\ell)}
  &= \mathrm{corr}(\mathbf{D}_{\mathrm{emb}}^{(\ell)}, \mathbf{D}_{\mathrm{platial}}\mid\mathbf{D}_{\mathrm{spatial}}) \\
  &\quad - \mathrm{corr}(\mathbf{D}_{\mathrm{emb}}^{(\ell)}, \mathbf{D}_{\mathrm{spatial}}\mid\mathbf{D}_{\mathrm{platial}})
\end{aligned}
\end{equation}
using Spearman partial correlations: negative $\Delta r$ means the embedding
geometry is more aligned with metric distance than administrative
hierarchy at that layer, positive means more aligned with hierarchy.
We complement $\Delta r$ with the distance-based redundancy analysis (dbRDA)
$\Delta R^2$, which partitions variance at the location level. Since
pair-level $\Delta r$ suffers from non-independence
\citep{legendre2010mantel,guillot2013dismantling}, we report
bootstrap CIs over locations rather than over pairs, and we rely on
location-level dbRDA together with instance-level probing and
parent-recovery tools
\citep{legendre1999dbrda,belinkov2022probing,hewitt2019probes}
when forming claims.

To compare neural representational shapes across language models or prompts, we compute the
Pearson correlation of the upper-triangular pairwise-cosine vectors of
two distance matrices:
\begin{equation}
r_{\mathrm{RSA}}(\mathbf{D}_A, \mathbf{D}_B) =
  \mathrm{Pearson}\bigl(
    \operatorname{triu}(\mathbf{D}_A),\,\operatorname{triu}(\mathbf{D}_B)
  \bigr).
\end{equation}
Here $\operatorname{triu}$ denotes the strict upper triangle, excluding
the diagonal. This is the standard Representational Similarity Analysis (RSA)
\citep{kriegeskorte2008representational}; among the alternatives
(SVCCA \citep{raghu2017svcca}, PWCCA \citep{morcos2018pwcca}, CKA
\citep{kornblith2019cka}), it has the practical advantage of not
requiring matched hidden dimensionality.

For the subspace intervention, we use iterative null-space projection
(INLP)~\citep{ravfogel2020inlp} rather than decoder-token or unembedding directions. The
metric-spatial subspace is fit by repeatedly training held-out
latitude/longitude ridge probes and removing their coefficient
directions. The hierarchical-platial subspace is fit by repeatedly
training a one-vs-rest country classifier and removing leading right
singular directions of the classifier weight matrix. We then project
place, admin1, and country residuals orthogonally to the learned
subspace and re-evaluate coordinate probes, hierarchy-label probes, and
admin1$\to$country parent-disjoint recovery. A rank-matched random
subspace calibrates the effect of removing uninformative directions.

The PPMI--SVD baselines turn the corpus-statistical explanation into
falsifiable tests. If metric spatial or hierarchical platial structure is already
latent in text co-occurrence, then shallow distributional embeddings
built without any transformer should recover part of the same
structure. We use two baselines. On HGCD, Wikipedia-outlink pair
indicators give an observed place-place co-occurrence graph
(Appendix~\ref{sec:appendix_corpus}). On GPH-30K, a full-coverage
place-context matrix uses explicit geographic descriptors---continent,
subregion, country, admin1, timezone, and feature type---but no
coordinate tokens (Appendix~\ref{sec:appendix_gph_context_ppmi}). This
second baseline is intentionally strong: it tests whether hierarchy
metadata alone is sufficient to induce approximate metric structure,
not whether every pretraining mention supplies the same fields. In both cases we
compute PPMI with context smoothing \citep{levy2015improving}, take
the top singular vectors scaled by $\sqrt{\sigma}$, and run the same
probe and distance-geometry analyses. For mediation, we add the
resulting corpus distance $\mathbf{D}_{\mathrm{cooc}}$ to the distance
regression
$\mathbf{D}_{\mathrm{emb}}\sim \mathbf{D}_{\mathrm{spatial}}+
\mathbf{D}_{\mathrm{platial}}+D_{\mathrm{cooc}}$ (Appendix~\ref{sec:appendix_cooc_mediation}).

\subsection{EVIDENCE HIERARCHY}
\label{sec:evidence_hierarchy}

The main text follows the argument in the order needed for our central
claim. First, we use GPH-30K to show that metric
coordinates and administrative parents of places are both recoverable at scale.
Second, a layer sweep asks when each level of the hierarchical-place tree becomes
available in relative depth. Third, we test whether final-layer
pairwise geometry retains the administrative place tree even when
coordinate probes succeed. Fourth, we use a
decoder-independent hierarchy-recovery experiment: a linear map from
child-node hidden states must retrieve the correct parent-node
hidden state. Finally, HGCD is used only for its intended role: a
conflict diagnostic where metric distance and administrative-tree
distance disagree.

The corpus-statistical hypothesis is evaluated alongside this
hierarchy: before attributing either geographic view to a special
neural mechanism, we ask whether low-order co-occurrence already
contains the relevant signal and whether language models make metric spatial and hierarchical platial information jointly available in the
same residual stream, recover hierarchy edges as
in-support relations, and learn a transferable
platial relation that generalizes to unseen parents within context.

\section{EXPERIMENT RESULTS: METRIC SPATIAL AND HIERARCHICAL PLATIAL REPRESENTATIONS}
\label{sec:results}

We first ask which geographic information is linearly present in the
residual stream. Unlike a pure coordinate-probing study, every
location here has both a metric target and a place in an
administrative hierarchical tree. This lets us evaluate spatial/platial representation coexistence directly:
latitude/longitude measure continuous metric space, while admin1,
country, subregion, and continent labels measure discrete
hierarchical platial structure.
HGCD is introduced after the large-scale test on GPH-30K, to ask what
happens when the two views make opposing predictions.

\subsection{BROAD COVERAGE: METRIC SPATIAL AND HIERARCHICAL PLATIAL VIEWS ARE BOTH AVAILABLE}
\label{sec:large_hierarchy_results}

For each model in the open-weight Llama/Qwen model panel, we extract
last-token residuals for 30,000 locations in GPH-30K under the bare
prompt and evaluate five
final-layer probes: ridge regression for latitude/longitude, and
linear classifiers for continent, subregion, country, and admin1, respectively. One novelty of this work lies in the comparison between the spatial metric and the platial hierarchy in neural representations of LLMs. Table~\ref{tab:large_hierarchy}
shows that the coarse and middle platial hierarchy levels are clearly available
at scale, while the finest level is much weaker. Llama-3.1-70B is the
strongest broad model on the coordinate and admin1 probes
(coord $R^2=0.812$, continent $0.902$, admin1 $0.260$), and
Llama-2-70B is nearly tied while slightly leading subregion ($0.835$) and country recovery
($0.675$). Qwen-2.5 improves substantially from 0.5B to 14B/72B
(coord $R^2=0.510\to0.766/0.783$), although the 32B and 72B points
are not monotone on every label. Qwen3 also improves with scale, but
Qwen3-32B (coord $R^2=0.734$, country $0.599$) remains below the
large Qwen-2.5 and Llama checkpoints on broad probes. Across the full
series, continent and subregion accuracy are robustly above chance,
country accuracy reaches the $0.67$ range for the strongest models,
and admin1 remains the weakest tier. We therefore treat the admin1
probe as coarse but geographically
coherent rather than as a strong recovery result like that in other higher-level place levels, and we let
coarser tiers (continent, subregion, country) carry the headline
coexistence claim.

\begin{table}[h]
\caption{\small Broad-coverage metric-spatial and hierarchical-platial probes on GPH-30K
locations. All entries use final-layer bare-prompt residuals. Coord
$R^2$ is the mean latitude/longitude ridge-regression $R^2$; Cont.,
Subreg., Country, and Admin1 are linear-probe accuracies for
administrative hierarchy labels. Blocks separate small and large
checkpoints; arrows indicate whether larger values are better.}
\label{tab:large_hierarchy}
\centering
\small
\setlength{\tabcolsep}{4pt}
\resizebox{\linewidth}{!}{%
\begin{tabular}{lrrrrr@{\hspace{1.0em}}lrrrrr}
\toprule
\multicolumn{6}{c}{\textbf{Small models (0.5B--8B)}} & \multicolumn{6}{c}{\textbf{Large models (14B--72B/70B)}} \\
Model & Coord $R^2 \uparrow$ & Cont. $\uparrow$ & Subreg. $\uparrow$ & Country $\uparrow$ & Admin1 $\uparrow$ & Model & Coord $R^2 \uparrow$ & Cont. $\uparrow$ & Subreg. $\uparrow$ & Country $\uparrow$ & Admin1 $\uparrow$ \\
\midrule
Qwen-2.5-0.5B & 0.510 & 0.740 & 0.598 & 0.436 & 0.153 & Qwen-2.5-14B & 0.766 & 0.874 & 0.793 & 0.624 & 0.236 \\
Qwen-2.5-1.5B & 0.646 & 0.812 & 0.696 & 0.519 & 0.193 & Qwen-2.5-32B & 0.762 & 0.870 & 0.786 & 0.612 & 0.234 \\
Qwen-2.5-3B & 0.698 & 0.838 & 0.735 & 0.553 & 0.209 & Qwen-2.5-72B & 0.783 & 0.878 & 0.796 & 0.623 & 0.240 \\
Qwen-2.5-7B & 0.735 & 0.854 & 0.760 & 0.581 & 0.225 & Qwen3-14B & 0.724 & 0.851 & 0.762 & 0.592 & 0.226 \\
Qwen3-4B & 0.626 & 0.808 & 0.698 & 0.532 & 0.200 & Qwen3-32B & 0.734 & 0.856 & 0.764 & 0.599 & 0.228 \\
Qwen3-8B & 0.690 & 0.838 & 0.740 & 0.573 & 0.217 & Llama-3.1-70B & \textbf{0.812} & \textbf{0.902} & 0.833 & 0.672 & \textbf{0.260} \\
Llama-3.2-3B & 0.767 & 0.873 & 0.800 & 0.634 & 0.241 & Llama-2-70B & 0.801 & 0.899 & \textbf{0.835} & \textbf{0.675} & 0.257 \\
Llama-3.1-8B & \textbf{0.800} & \textbf{0.895} & \textbf{0.829} & \textbf{0.672} & \textbf{0.257} &  &  &  &  &  &  \\
\bottomrule
\end{tabular}%
}

\vspace{-1em}
\end{table}


\subsection{HIERARCHY EDGES EMERGE AT DIFFERENT DEPTHS}
\label{sec:hierarchy_depth}

Final-layer probes establish the availability of spatial/platial neural representations, but flat label probes are
not the right tool for identifying place hierarchy levels:
continent, subregion, country, and admin1 labels are nested, so a
single strengthening place-identity signal can make all four curves
rise together. We therefore use
the edge-conditioned parent recovery. For each edge in the GPH-30K platial tree,
we train a linear map from child-node residuals to parent-node
residuals and retrieve the parent by cosine similarity. To remove
easy coarse cues, we also score each edge within the relevant context:
place$\to$admin1 among admin1 units in the same country,
admin1$\to$country among countries in the same subregion, and
country$\to$subregion among subregions in the same continent. Node
prompts are parent-free (e.g., an admin1 node is prompted by its own
name, not ``admin1, country''), preventing the parent label from being
copied from the prompt text.

\begin{figure}[h]
\centering
\includegraphics[width=0.85\linewidth]{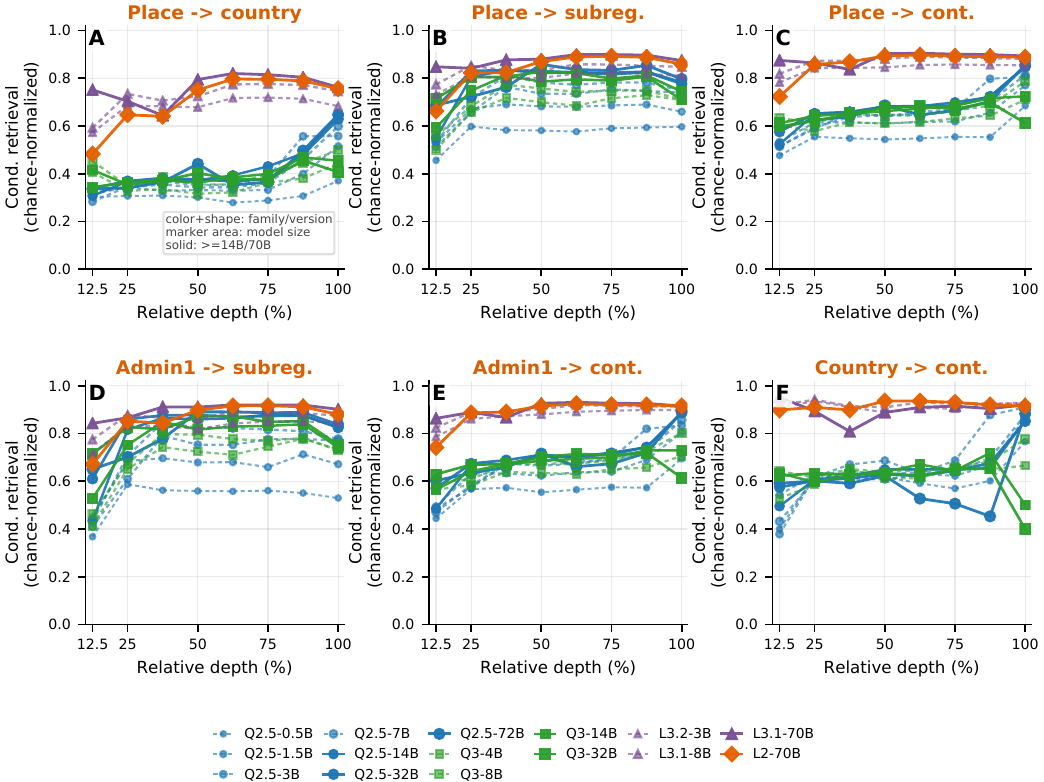}
\caption{\small Layer-wise non-adjacent ancestor recovery on GPH-30K. Each
panel shows one skipped child-to-ancestor map using chance-normalized
context-conditioned retrieval across the Qwen/Llama series; solid
lines are the large checkpoints and thin dashed lines are the
small/mid checkpoints. Skipped ancestor information is
available across hierarchical tree depth and differs by edge type:
place$\to$subregion and admin1$\to$subregion emerge early, while
place$\to$country and place$\to$continent become strongest late for
several Qwen models.}
\label{fig:ancestor_layerwise_new}
\vspace{-1em}
\end{figure}
\begin{figure}[t]
\centering
\includegraphics[width=0.85\linewidth]{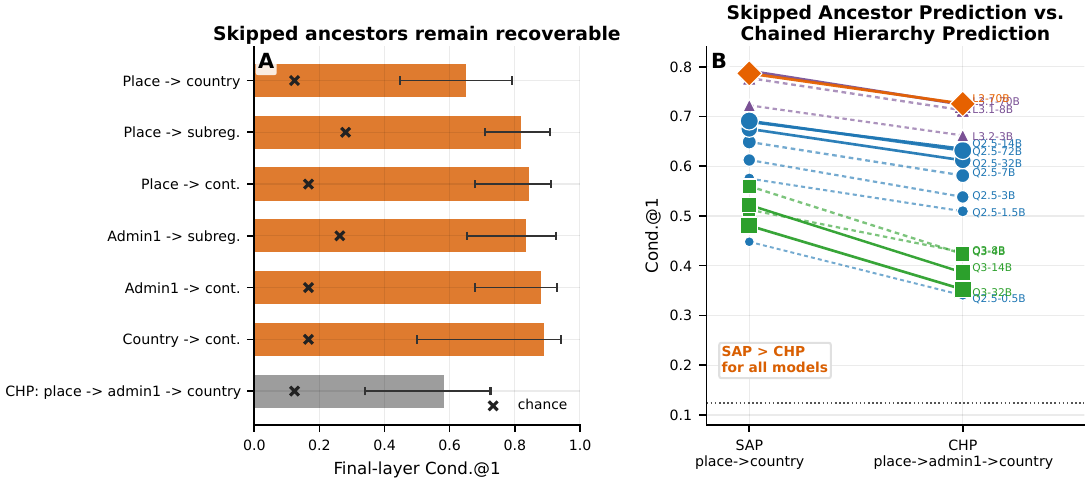}
\caption{\small Final-layer skipped ancestor prediction and chained hierarchy prediction. \textbf{(A)}
Median Cond.@1 across the Qwen/Llama series, with
bars spanning the model range and crosses marking chance. SAP
maps are well above chance; the gray row is the CHP
place$\to$admin1$\to$country path. \textbf{(B)} Per-model paired
comparison for place$\to$country. Every checkpoint has higher SAP
recovery than CHP recovery, showing that country information is
readable from place states and not solely obtained by chaining adjacent
hierarchy maps.}
\label{fig:direct_composed_new}
\end{figure}

\paragraph{Skipped Ancestor Prediction (SAP) versus Chained Hierarchy Prediction (CHP).}
The adjacent-edge experiment is intentionally strict: it asks whether
each local tree relation can be recovered as a child-to-parent map.
We also test non-adjacent ancestor recovery to distinguish local-edge
chaining from skipped prediction to coarse ancestors.
Figures~\ref{fig:ancestor_layerwise_new}--\ref{fig:direct_composed_new}
visualize the layer-wise place ancestor experiment, and
Table~\ref{tab:hierarchy_ancestor_depth} (Appendix~\ref{sec:appendix_GPHanalysis}) shows the corresponding
summary statistics. SAP maps are strong across the
Qwen/Llama model series. Across all full-series checkpoints, SAP
place$\to$country recovery reaches median Cond.@1 $0.649$
[$0.448$, $0.792$] against by chance $0.124$, with the large-model
subset reaching $0.689$ [$0.480$, $0.792$]. Coarser
place$\to$subregion and place$\to$continent maps are even stronger.
However, the CHP path, place$\to$admin1$\to$country, is
consistently weaker (full-series median $0.581$, large-subset median
$0.632$), although still far above chance. It suggests that 
non-adjacent administrative levels are directly connected in the
residual representation rather than only recoverable through consecutive
hierarchy edges.

\paragraph{What the linear map generalizes to.}
The top-1 retrieval accuracy Cond.@1 column in Table~\ref{tab:hierarchy_edge_depth} uses
stratified $5$-fold cross-validation, so each parent label can appear
in both the train and the test fold. The right-most column reports the
\emph{parent-disjoint} retrieval test: we hold parents out at training
time using \texttt{GroupKFold} on the parent label, so the held-out
parent appears only as a within-context retrieval candidate. The
parent-disjoint result is mixed and tightens what the relational claim
should say.
Admin1$\to$country is the one edge where the linear map clearly
generalizes to held-out countries across the Qwen/Llama series.
In the small/mid checkpoints, parent-disjoint accuracy Cond.@1 is
$0.169$ [$0.140$, $0.214$] against a chance of $0.112$; in the
large checkpoints, the corresponding median is $0.150$
[$0.114$, $0.185$]. A split-seed confidence interval on the
per-seed-mean accuracy across five \texttt{GroupKFold}
country-partition seeds per large model shows the strongest new
generalization in Qwen-2.5-32B/72B ($0.198\pm0.007$ and
$0.199\pm0.009$), while Llama-3.1-70B and Llama-2-70B remain above
chance but weaker ($0.148\pm0.005$ and $0.135\pm0.007$);
Appendix Table~\ref{tab:admin_country_split_seed_large} reports the full
large-model split summary. As a causal check, on
three representative Qwen/Llama models we use iterative null-space
projection \citep{ravfogel2020inlp} to remove model-specific
metric-spatial subspaces until the held-out coordinate signal is
nearly gone (Table~\ref{tab:subspace_erasure_main}). The required
ranks are large ($k=406,250,290$), and final 5-fold coordinate
recovery drops from $+0.690$--$+0.800$ to negative $R^2$
($-0.131$--$-0.061$). Despite this, country accuracy changes only
from $0.581{\to}0.562$, $0.574{\to}0.563$, and $0.673{\to}0.672$;
admin1 accuracy is unchanged at three decimals; and the
admin1$\to$country parent-disjoint map is preserved
($0.208{\to}0.219$, $0.174{\to}0.171$, $0.153{\to}0.172$). A
rank-matched random subspace has no comparable effect. The surviving
admin1$\to$country relational claim is therefore not a downstream
consequence of linear coordinate predictability. The reverse direction
is intentionally reported more narrowly: a deeper rank-$240$
country-INLP control weakens country accuracy by about $10$--$12\%$
relative but does not erase it, so we do not claim a clean
bidirectional double dissociation.

\begin{table}[h]
\caption{\small Selective INLP erasure on three representative Llama/Qwen
checkpoints. Coord $R^2$ is the mean held-out latitude/longitude
ridge-regression $R^2$; Country and Admin1 are $5$-fold classifier
accuracies. A1$\to$C PD is admin1$\to$country parent-disjoint Cond.@1
averaged over three \texttt{GroupKFold} country-partition seeds.
INLP-metric and INLP-hier remove learned metric or country-classifier
subspaces; random is rank-matched.}
\label{tab:subspace_erasure_main}
\centering
\footnotesize
\setlength{\tabcolsep}{4pt}
\begin{tabular}{llcccc}
\toprule
\textbf{Model} & \textbf{Erasure} & \textbf{Coord $R^2 \uparrow$} & \textbf{Country $\uparrow$} & \textbf{Admin1 $\uparrow$} & \textbf{A1$\to$C PD $\uparrow$} \\
\midrule
\multirow{4}{*}{Qwen-2.5-7B}
 & none           & $+0.735$ & 0.581 & 0.224 & 0.208 \\
 & INLP-metric ($k{=}406$) & $-0.061$ & 0.562 & 0.224 & 0.219 \\
 & INLP-hier ($k{=}240$)   & $+0.649$ & 0.519 & 0.209 & 0.217 \\
 & random ($k{=}406$)      & $+0.734$ & 0.576 & 0.221 & 0.211 \\
\midrule
\multirow{4}{*}{Qwen3-8B}
 & none           & $+0.690$ & 0.574 & 0.216 & 0.174 \\
 & INLP-metric ($k{=}250$) & $-0.131$ & 0.563 & 0.216 & 0.171 \\
 & INLP-hier ($k{=}240$)   & $+0.607$ & 0.507 & 0.209 & 0.179 \\
 & random ($k{=}250$)      & $+0.689$ & 0.572 & 0.216 & 0.177 \\
\midrule
\multirow{4}{*}{Llama-3.1-8B}
 & none           & $+0.800$ & 0.673 & 0.259 & 0.153 \\
 & INLP-metric ($k{=}290$) & $-0.073$ & 0.672 & 0.259 & 0.172 \\
 & INLP-hier ($k{=}240$)   & $+0.754$ & 0.605 & 0.248 & 0.147 \\
 & random ($k{=}290$)      & $+0.798$ & 0.673 & 0.260 & 0.153 \\
\bottomrule
\end{tabular}
\vspace{-1em}
\end{table}

For place$\to$admin1, parent-disjoint accuracy falls back to the
chance level in both groups ($0.066$ and $0.061$ vs.\ chance  $0.071$), so the random-CV recovery on this edge
is largely in-support recovery rather than a transferable
relation. Country$\to$subregion also sits below chance under the
strict parent-out split ($0.139$ and $0.128$ vs.\ chance $0.263$),
which we read as the country-to-subregion linear map being too
low-capacity for the $24$-subregion candidate set once the held-out
subregion is unseen at training time, rather than as evidence against
any country$\to$subregion structure. Subregion$\to$continent is
unstable under parent-out because continent-out is almost the same as
candidate-out for that edge. Appendix~\ref{sec:appendix_e25} reports
the per-model parent-disjoint and continent-held-out tables that this
column summarizes. The relational hierarchy claim is therefore
sharpest at admin1$\to$country, where it survives parent-disjoint
generalization, and is bounded to in-support recovery for the other
tree edges.


\begin{table}[h]
\caption{\small Parent-conditioned hierarchy-edge recovery on GPH-30K across
the Qwen/Llama series. Rows report median [min--max] separately for
small/mid and large checkpoints. Cond.@1 is top-1  accuracy for retrieval within the relevant
parent context; Global@1 is top-1 accuracy for retrieval among all parent candidates at that
tree depth. Chance corresponds to the average reciprocal of the candidate set size. Emergence is the first sampled relative depth reaching
$90\%$ of the model's best chance-normalized conditional retrieval.
Parent-out @1 holds parent labels out during training using
\texttt{GroupKFold}; Arrows indicate whether larger or smaller values
are better.}
\label{tab:hierarchy_edge_depth}
\centering
\small
\setlength{\tabcolsep}{4pt}
\resizebox{\linewidth}{!}{\begin{tabular}{llrrrrr}
\toprule
Edge & Models & Cond.@1 $\uparrow$ & Global@1 $\uparrow$ & Chance $\downarrow$ & Emergence $\downarrow$ & Parent-out @1 $\uparrow$ \\
\midrule
Place$\to$admin1 & 0.5B--8B & 0.136 [0.098--0.198] & 0.080 [0.026--0.157] & 0.071 & 25\% [11\%--100\%] & 0.066 [0.058--0.075] \\
Place$\to$admin1 & 14B--72B/70B & 0.164 [0.136--0.222] & 0.108 [0.083--0.179] & 0.071 & 62\% [12\%--88\%] & 0.061 [0.058--0.068] \\
Admin1$\to$country & 0.5B--8B & 0.612 [0.448--0.796] & 0.511 [0.305--0.757] & 0.112 & 100\% [25\%--100\%] & \textbf{0.169 [0.140--0.214]} \\
Admin1$\to$country & 14B--72B/70B & 0.706 [0.592--0.820] & 0.634 [0.491--0.780] & 0.112 & 100\% [12\%--100\%] & \textbf{0.150 [0.114--0.185]} \\
Country$\to$subreg. & 0.5B--8B & 0.737 [0.664--0.845] & 0.666 [0.562--0.814] & 0.263 & 25\% [12\%--75\%] & 0.139 [0.111--0.155] \\
Country$\to$subreg. & 14B--72B/70B & 0.735 [0.646--0.832] & 0.686 [0.540--0.810] & 0.263 & 25\% [12\%--38\%] & 0.128 [0.075--0.217] \\
Subreg.$\to$cont. & 0.5B--8B & 0.771 [0.750--0.875] & 0.771 [0.750--0.875] & 0.167 & 52\% [11\%--100\%] & 0.000 [0.000--0.208] \\
Subreg.$\to$cont. & 14B--72B/70B & 0.750 [0.458--0.792] & 0.750 [0.458--0.792] & 0.167 & 12\% [12\%--100\%] & 0.000 [0.000--0.083] \\
\bottomrule
\end{tabular}
}
\vspace{-1em}
\end{table}

\subsection{GPH-30K: SPATIAL AND PLATIAL STRUCTURES COEXIST AT LARGE}
\label{sec:large_tree_geometry}

The probe results above show that coordinates and parent labels of places are
linearly recoverable. We then ask a related question: whether the
\emph{global geometry} of the same final-layer residuals is organized
more by metric distance or by platial tree distance. On a
stratified sample of 5,000 locations from GPH-30K, we sample one
million location pairs per model and compare three pairwise
distances: cosine distance between
final-layer residuals, log geodesic distance, and unweighted
tree-path distance in the platial administrative hierarchy:
We report partial Spearman correlations, so
$r_{\mathrm{spatial}\mid\mathrm{platial}}$ measures metric-spatial
alignment after controlling for hierarchical-platial distance, and
$r_{\mathrm{platial}\mid\mathrm{spatial}}$ measures hierarchical-platial
alignment after controlling for metric-spatial distance.

\begin{figure}[h]
\centering
\includegraphics[width=0.85\linewidth]{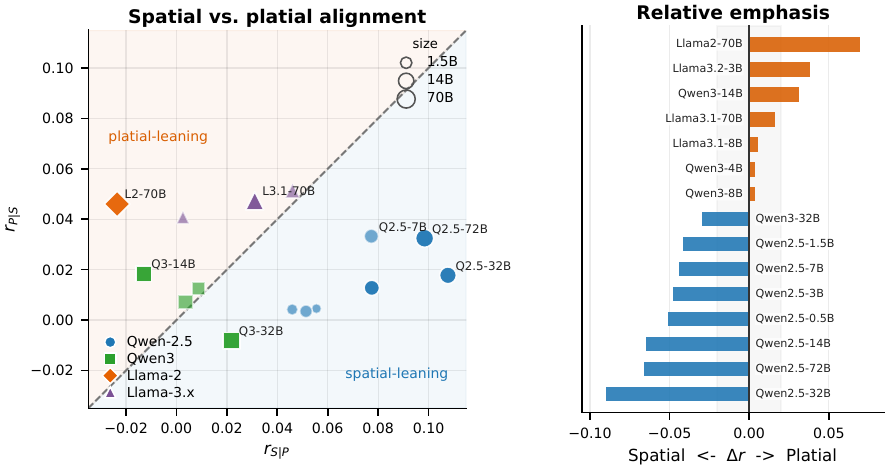}
\caption{\small Large-sample final-layer spatial-vs-platial alignment on GPH-30K.
The left panel plots partial alignment with $\mathbf{D}_{\mathrm{spatial}}$ against
partial alignment with $\mathbf{D}_{\mathrm{platial}}$; the right panel
$\Delta=r_{\mathrm{platial}\mid\mathrm{spatial}}-
r_{\mathrm{spatial}\mid\mathrm{platial}}$. Qwen-2.5 are
spatial-leaning through 72B, Llama-70B checkpoints are mixed/platial,
and Qwen3 changes sign between 14B and 32B.}
\label{fig:large_tree_geometry}
\end{figure}

Figure~\ref{fig:large_tree_geometry} and
Table~\ref{tab:large_tree_geometry} (Appendix \ref{sec:appendix_GPHanalysis}) show that global final-layer
geometry is not identical to linear probe availability. The Qwen-2.5
$\Delta = r_{\mathrm{platial}\mid\mathrm{spatial}}-
r_{\mathrm{spatial}\mid\mathrm{platial}}$ values remain negative across
0.5B--72B ($-0.042$ to $-0.090$), meaning metric distance has stronger
partial alignment than tree distance even at large scale. Llama shifts
in the other direction: Llama-2-70B is the most tree-favored model
($\Delta=+0.070$), and Llama-3.1-70B is mildly tree-favored
($+0.016$). Qwen3 is mixed: Qwen3-14B is mildly platial
($+0.031$), while Qwen3-32B is mildly spatial ($-0.030$). We
deliberately phrase this as a final-layer geometry profile rather
than a causal scaling law because the absolute partial correlations
are small and the pair-sampling design still inherits pairwise
non-independence. Even with that caution, a feature can be linearly
decodable without being the only dominant global pairwise-distance
geometry of the final layer (Table~\ref{tab:large_hierarchy}), so we
interpret Table~\ref{tab:large_tree_geometry} as a descriptive
comparison of final-layer global shape, not as evidence that any model
or family is exclusively metric spatial or exclusively hierarchical
platial. GPH-30K establishes
that coordinate and hierarchical platial information are both available at scale;
HGCD then becomes a targeted disagreement test rather than the source
of the paper's coverage.

\subsection{HGCD: METRIC SPATIAL AND HIERARCHICAL PLATIAL STRUCTURES DISAGREE AT TIMES}
\label{sec:rotation}

\begin{figure}[h]
\centering
\includegraphics[width=0.95\linewidth]{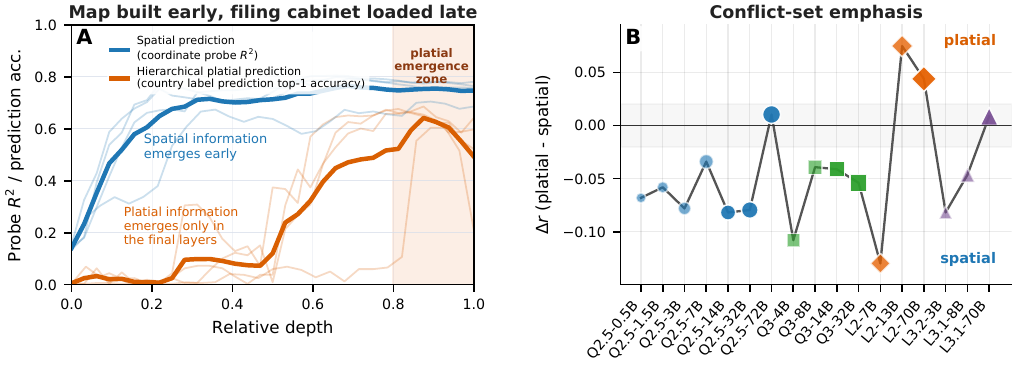}
\caption{\small HGCD conflict-set summaries. \textbf{(A)} Layer-wise
spatial and hierarchical-platial prediction curves for the
7B/8B models on HGCD, showing coordinate prediction across depth and
late country-label prediction. \textbf{(B)} On the full 318
location-conflict set, negative
$\Delta r=r_{\mathrm{platial}\mid\mathrm{spatial}}-
r_{\mathrm{spatial}\mid\mathrm{platial}}$ indicates stronger metric than
tree alignment. Smaller Qwen/Llama checkpoints are mostly
spatial-leaning, Llama-2-70B is platial-leaning, and
Llama-3.1-70B/Qwen-2.5-72B are mixed.}
\label{fig:hgcd_conflict}
\vspace{-1em}
\end{figure}

GPH-30K establishes broad availability. HGCD asks a
different question: when coordinate distance and administrative-tree
distance make opposite predictions, which geometry is emphasized by a
hidden state? Figure~\ref{fig:hgcd_conflict} first gives the layer-wise
diagnostic that motivates this conflict test: spatial coordinate
information emerges early, while hierarchical-platial label prediction
is strongest near the final layers. We then compute $\Delta r$ over all $50{,}403$ location pairs of the
318-location conflict set, where negative values mean the embedding
geometry is closer to metric distance and positive values mean it is
closer to the administrative tree after controlling for the other
distance matrix.

The location conflict diagnostic set HGCD is deliberately smaller than
GPH-30K, so we use it only after the large-scale coverage analysis
results. Table~\ref{tab:hgcd_conflict_geometry}
(Appendix~\ref{sec:appendix_HGCD_finallayer}) 
shows that the smaller
Qwen/Llama checkpoints are mostly spatial-leaning on HGCD. The large
models are more heterogeneous:
Llama-2-70B becomes platial ($\Delta r=+0.044$), while
Llama-3.1-70B and Qwen-2.5-72B are mixed
($+0.009$ and $+0.010$). Qwen-2.5-14B/32B and Qwen3-14B/32B remain
spatial. This does not contradict the GPH-30K hierarchy results:
hierarchy information is recoverable at scale, but when physical
proximity and administrative membership are forced to disagree,
final-layer geometry can follow different views depending on family,
generation, and scale. The layer-wise diagnostic in
Figure~\ref{fig:hgcd_conflict}A helps explain why conflict behavior is
not reducible to broad availability: spatial and hierarchical-platial
predictions have different depth profiles before the final-layer
conflict geometry is measured.

\section{DISCUSSION}
\label{sec:conclusion}

In this research, we construct a global hierarchical platial structure, extract residual-stream
activations for 30,000 locations, and ask whether a single hidden
state in LLMs supports both metric spatial and hierarchical platial information. The answer is
yes. Coordinates are linearly recoverable, coarse hierarchy labels are
linearly recoverable, and several child-to-parent relations can be
retrieved by linear maps. The strongest relational result is
admin1$\to$country: it remains above chance when parent countries are
held out during training, which separates it from simple memorization
of known child--parent pairs.
The results also show why coordinate probes alone are incomplete.
Final-layer embedding geometry can be spatial-leaning, balanced, or mildly
platial-leaning depending on model family, generation, and scale. HGCD turns this into a
direct disagreement test: when physical proximity and administrative
membership make opposing predictions, smaller Qwen/Llama checkpoints
mostly emphasize metric proximity, but Llama-2-70B becomes platial and
Llama-3.1-70B/Qwen-2.5-72B are mixed. Broad availability therefore
does not determine which geographic view dominates a particular
representation.

The corpus baselines make the interpretation more concrete.
Distance-sensitive Wikipedia links recover a map-like embedding on
HGCD, and full-coverage place-context PPMI recovers much of the
GPH-30K hierarchy while also approximating coordinates without
coordinate tokens. These baselines show that ordinary text already
contains the raw material for both views. The transformer-specific
finding is that trained LLMs keep continuous metric structure and
discrete hierarchical platial structure jointly available in the same residual
stream, with different hierarchy edges emerging at different depths
and different geometric views winning under conflict. This work offers insights into the neural representations of our physical world in LLMs toward geospatial intelligence.

\bibliographystyle{iclr2027_conference}
\bibliography{custom}

\newpage
\appendix

\section{APPENDIX GUIDE}
\label{sec:appendix_guide}

The appendix is organized as a verification path for the paper rather
than as a chronological experiment log. A reader who wants to audit
the main claim should read the sections in order: first the benchmark
and protocol definitions, then the co-occurrence and geometry
evidence, and finally the hierarchy robustness checks.

\paragraph{Anonymous reproducibility repository.}
Code, data files, cached experiment summaries, and figure-generation scripts
are available at:
\url{https://anonymous.4open.science/r/ICLR_LinguisticCartography-2E89}.

\begin{table}[h]
\caption{Appendix organization. Sections are ordered as a verification
path rather than as a chronological experiment log.}
\label{tab:appendix_guide}
\centering
\footnotesize
\setlength{\tabcolsep}{4pt}
\begin{tabular}{p{0.22\linewidth}p{0.34\linewidth}p{0.34\linewidth}}
\toprule
\textbf{Appendix block} & \textbf{Purpose} & \textbf{Sections} \\
\midrule
Related work / scope & Preserve the full literature context and state what the representation-based evidence can and cannot support. &
\ref{sec:appendix_related}, \ref{sec:appendix_scope_notes} \\
Benchmark / protocols & Document GPH-30K and HGCD construction, probe definitions, distance choices, release contents, and compute setup. &
\ref{sec:appendix_gph_details}--\ref{sec:appendix_impl} \\
Co-occurrence baselines & Test whether shallow corpus-statistical signals can recover metric-spatial or hierarchical-platial structure. &
\ref{sec:appendix_corpus}--\ref{sec:appendix_cooc_mediation} \\
Qwen/Llama series geometry & Summarize the scale, family, depth, HGCD conflict, and hierarchy-PCA analyses that extend the main figures. &
\ref{sec:appendix_layer_family_summary}--\ref{sec:appendix_hierarchy_pca_models} \\
Hierarchy robustness & Bound the parent-recovery claim with parent-held-out splits, large-model seed summaries, selective subspace erasure, rank sweeps, and external-family checks. &
\ref{sec:appendix_e25}--\ref{sec:linear_hierarchy} \\
\bottomrule
\end{tabular}
\end{table}

\paragraph{Evidence tiers.}
The appendix uses three tiers. \textbf{Tier 1} is load-bearing for the
paper's central claim: large-scale coordinate probes, hierarchy-label
probes, linear parent recovery, and HGCD metric-vs-tree geometry.
\textbf{Tier 2} checks robustness to distance metrics, co-occurrence
baselines, data splits, and model family. Decoder-token diagnostics are limited to the label-prediction curve of Figure~\ref{fig:hgcd_conflict}A because the
main hierarchy claim is decoder-independent.

\section{RELATED WORK AND SCOPE}
\label{sec:appendix_extended_related}

\subsection{RELATED WORK}\label{sec:appendix_related}
This paper builds on three lines of work. First, coordinate-probing
studies show that language-model activations linearly encode
latitude, longitude, and time across multiple scales
\citep{gurnee2024language}, while geospatial NLP work documents both
geographic competence and spatial distortions in model outputs
\citep{manvi2024geollm,manvi2024geobiased,fulman2024distortions,decoupes2025geographical}.
We keep the coordinate-probe question but add a second structure: the
administrative hierarchy containing each place.

Second, geography distinguishes metric \emph{space} from contextual
\emph{place}; we refer to place-based hierarchical organization as
\emph{hierarchical platial} structure \citep{tuan1977space,goodchild2011formalizing}. Human
spatial judgments and neural navigation systems also mix metric and
categorical structure
\citep{stevens1978distortions,hirtle1985evidence,okeefe1978hippocampus,moser2008place,banino2018vector}.
Our contribution is to make the same distinction operational inside
LLM hidden states, using one dataset that gives each place both
coordinates and a complete administrative path.

Third, our measurements use standard interpretability tools: linear
probes \citep{alain2016probes,belinkov2022probing}, structural
probing ideas \citep{hewitt2019probes}, representational similarity
\citep{kriegeskorte2008representational}, and linear maps between
related residual-stream representations. The main evidence is
decoder-independent: we use hidden-state probes, parent retrieval,
and pairwise geometry rather than country-token output scores.

Finally, language itself contains geographic structure. Linguistic co-occurrence
statistics are distance-sensitive
\citep{tobler1970firstlaw,louwerse2009spatial}, and distributional
symmetries can shape representation geometry
\citep{karkada2026symmetry}. We therefore treat co-occurrence as a
testable baseline. Appendices~\ref{sec:appendix_corpus}--\ref{sec:appendix_cooc_mediation} report the corresponding PPMI--SVD controls.

The geographic distinction motivating the paper, prior work
on coordinate representations, hierarchy-oriented probing tools, and
the corpus-statistical view that motivates our PPMI--SVD controls.

\paragraph{Space, place, and hierarchical platial structure.}
GIScience distinguishes \emph{space}, a metric coordinate frame, from
\emph{place}, an administrative, social, or contextual unit
\citep{tuan1977space,goodchild2011formalizing}. We use
\emph{hierarchical platial} for this place-based organization when it
is instantiated as an administrative hierarchy. Cognitive-map work
shows that human spatial judgments are not purely metric: borders,
regions, and category structure distort remembered distances
\citep{stevens1978distortions,hirtle1985evidence}. Neuroscience
gives a complementary picture in which hippocampal-entorhinal systems
encode navigational variables but also support task- and context-
dependent structure
\citep{okeefe1978hippocampus,moser2008place,banino2018vector}. We
use this distinction as a computational question: does a language
model represent only metric coordinates, only administrative
membership, or both?

\paragraph{Geography in language models.}
\citet{gurnee2024language} show that LLM hidden states linearly encode
latitude, longitude, and time across multiple spatial and temporal
scales. Their empirical style also motivates our presentation: build
a labeled dataset, extract residual-stream activations, train simple
linear readouts, and then test robustness and interpretation. Other
work studies geospatial knowledge and bias in model outputs, including
geographic attribute extraction, regional distortion, and uneven
coverage across places
\citep{manvi2024geollm,manvi2024geobiased,fulman2024distortions,decoupes2025geographical}.
Our paper differs by using one global place dataset with both
coordinates and administrative paths, then asking how metric spatial and
hierarchical platial views coexist in the same hidden states.

\paragraph{Hierarchical representations.}
Hierarchical structure is a natural target for probing because it
requires relations between levels rather than a single flat label.
Structural probes \citep{hewitt2019probes} and probing surveys
\citep{belinkov2022probing} highlight both the value and the
limitations of readout-based evidence. We therefore use hierarchy
probes only as an availability test and put more weight on
child-to-parent maps: a linear transformation from a child-node
representation should retrieve the parent-node representation. This
keeps the main hierarchy claim decoder-independent and avoids
country-token or unembedding-basis artifacts.

\paragraph{Representation comparisons and feature subspaces.}
Representational similarity analysis compares the geometry induced by
two distance matrices \citep{kriegeskorte2008representational}; CKA,
SVCCA, and PWCCA provide alternative ways to compare representation
spaces \citep{kornblith2019cka,raghu2017svcca,morcos2018pwcca}. We
use RSA because it can compare model representations, geodesic
distances, administrative-tree distances, and corpus baselines without
requiring matched dimensionality. Linear probes
\citep{alain2016probes,belinkov2022probing} provide the basic
coordinate and label readouts, while selective subspace erasure tests
whether metric information is necessary for the hierarchy readouts.

\paragraph{Corpus-distributional geography.}
Language statistics carry spatial signal
\citep{tobler1970firstlaw,louwerse2009spatial}; nearby places are
more likely to be discussed together, and administrative contexts
frequently mention countries, regions, and local units. Recent theory
argues that statistical symmetries can shape learned representational
geometry \citep{karkada2026symmetry}. We therefore treat
co-occurrence not as a nuisance but as an explicit hypothesis. On
HGCD, if co-occurrence induces the metric signal, then place-place
links should decay with distance, PPMI--SVD embeddings should recover
coordinates, and degree-preserving rewiring should remove the effect.
On GPH-30K, if ordinary geographic text supplies hierarchy context,
then a place-context PPMI--SVD baseline should recover both hierarchy
labels and approximate coordinates without coordinate tokens.
Appendices~\ref{sec:appendix_corpus}--\ref{sec:appendix_cooc_mediation}
test these predictions.

\subsection{SCOPE NOTES}
\label{sec:appendix_scope_notes}

The evidence in this paper is representational. Linear probes, parent
retrieval, RSA, and dbRDA show what information is available in hidden
states and how residual-stream geometry is organized; they do not by
themselves prove how a model uses that information during generation.
For that reason, the main text avoids decoder-facing country-token
readouts, except to measure the model's own label prediction in Figure~\ref{fig:hgcd_conflict}A. Tokenization choices, multi-token country names, and the
decoder basis can all affect output-token experiments without changing
the hidden-state geometry measured here.

GPH-30K is large and built from primary geospatial sources, but it is
not a census of every place on Earth. The construction requires valid
coordinates, complete hierarchy metadata, and a unique English or
romanized display name, so it is biased toward well-documented
populated places. The primary model analysis is also bounded to
Qwen/Llama series checkpoints. Pythia, OPT, and Mistral runs are
reported as external-family robustness checks rather than as part of
the main scaling or generation analysis.

The hierarchy claim has two strengths. Admin1$\to$country is the
strongest relational result because it remains above chance under
parent-disjoint country splits. The other edges show in-support
recovery but are weaker under parent-held-out tests: place$\to$admin1
falls to chance, country$\to$subregion is difficult when a subregion
is removed from training, and subregion$\to$continent is constrained
by having only six parent candidates. Finally, administrative
taxonomies are political artifacts rather than neutral ground truth.
We use standardized public sources for reproducibility, while noting
that disputed territories and heterogeneous subnational systems remain
unavoidable limitations of any global administrative hierarchy.

\section{BENCHMARK AND PROTOCOLS}
\label{sec:appendix_group_benchmark}

This block defines the broad-coverage hierarchy, the diagnostic set,
the probe/evaluation protocols, distance sensitivities, and compute
setup. It is placed first so later controls can refer back to stable
definitions.

\subsection{GPH-30K CONSTRUCTION DETAILS}
\label{sec:appendix_gph_details}

GPH-30K is built from primary geospatial sources rather than from a
prior LLM probing dataset. We start with the GeoNames
\texttt{cities5000} populated-place dump and join each record to
GeoNames \texttt{countryInfo.txt} and \texttt{admin1CodesASCII.txt}.
Natural Earth admin-0 metadata supplies continent and United Nations
regional labels, with REST Countries used as a fallback for small
territories. We keep only feature-class \texttt{P} populated places
with valid coordinates, a country code, an admin1 code and name, and
complete continent/subregion labels on one of the six populated
continents.

The eligible pool contains 68,277 locations. From this pool we select
30,000 locations with a deterministic coverage-preserving policy:
globally duplicated bare place names are removed; each country
receives a minimum quota where possible; additional locations are
allocated roughly in proportion to the square root of the eligible
country count; and a soft country-share cap prevents the largest
countries from dominating the sample. The released records include
GeoNames IDs, names, ASCII names, coordinates, timezone, country/admin1
codes, hierarchy labels, and prompt strings. The final
dataset contains 30,000 unique place names, 226 countries and
territories, 3,624 admin1 units, 24 subregions, 5 United Nations
regions, and all six populated continents.

\begin{table}[h]
\caption{GPH-30K continental coverage after coverage-preserving
sampling from eligible GeoNames populated places.}
\label{tab:gph_continent_coverage}
\centering
\footnotesize
\setlength{\tabcolsep}{5pt}
\begin{tabular}{lrrrrrr}
\toprule
Continent & Africa & Asia & Europe & North America & Oceania & South America \\
\midrule
Locations & 4,787 & 10,153 & 8,013 & 3,552 & 780 & 2,715 \\
\bottomrule
\end{tabular}
\end{table}

This dataset is intentionally a populated-place hierarchy: it supports
coordinate probes and hierarchy probes on exactly the same examples.
HGCD is retained as the smaller conflict diagnostic where metric and
hierarchy predictions are deliberately opposed.

\paragraph{Audit checks.}
The repository includes a dataset card and audit script
(\texttt{data/GPH30K\_DATASET\_CARD.md},
\texttt{scripts/audit\_gph30k.py}). The audit verifies that all
30,000 records have unique bare place names and unique GeoNames IDs;
all coordinates lie in valid latitude/longitude bounds; all required
hierarchy fields are present; all six populated continents are
represented; and the largest country share remains below the
predefined $8\%$ cap. The largest country is India with 2,291
locations ($7.64\%$). The sorted GeoNames-ID checksum prefix is
\texttt{4c0677c5c68ef87e}.

\subsection{GPH-30K place ancestor recovery}
\label{sec:appendix_GPHanalysis}
Here, we report more details on the non-adjacent ancestor recovery experiment results on GPH-30K dataset and the spatial-vs-platial alignment on 5,000 stratified
locations. 

\begin{table}[h]
\caption{\small Non-adjacent ancestor recovery on GPH-30K. Rows report
median [min--max] separately for the small/mid and large Qwen/Llama
series checkpoints. SAP maps recover coarse ancestors from
child-node residuals without putting the parent label in the child
prompt. The last row is CHP: it composes two separately trained
adjacent maps, place$\to$admin1 and admin1$\to$country, then retrieves
the country. SAP place$\to$country is consistently stronger than CHP,
showing that country information is present in place states while
adjacent hierarchy composition is only partial.}
\label{tab:hierarchy_ancestor_depth}
\centering
\footnotesize
\setlength{\tabcolsep}{4pt}
\begin{tabular}{llrrrr}
\toprule
Edge & Models & Cond.@1 $\uparrow$ & Global@1 $\uparrow$ & Chance $\downarrow$ & Emergence $\downarrow$ \\
\midrule
Place$\to$country & 0.5B--8B & 0.594 [0.448--0.777] & 0.505 [0.331--0.720] & 0.124 & 57\% [11\%--100\%] \\
Place$\to$country & 14B--72B/70B & 0.689 [0.480--0.792] & 0.611 [0.346--0.738] & 0.124 & 88\% [12\%--100\%] \\
Place$\to$subreg. & 0.5B--8B & 0.803 [0.710--0.890] & 0.727 [0.575--0.834] & 0.281 & 25\% [12\%--39\%] \\
Place$\to$subreg. & 14B--72B/70B & 0.844 [0.791--0.909] & 0.782 [0.735--0.856] & 0.281 & 25\% [12\%--50\%] \\
Place$\to$cont. & 0.5B--8B & 0.831 [0.737--0.901] & 0.831 [0.737--0.901] & 0.167 & 94\% [12\%--100\%] \\
Place$\to$cont. & 14B--72B/70B & 0.874 [0.677--0.911] & 0.874 [0.677--0.911] & 0.167 & 50\% [12\%--100\%] \\
Admin1$\to$subreg. & 0.5B--8B & 0.817 [0.653--0.909] & 0.747 [0.526--0.869] & 0.263 & 30\% [25\%--39\%] \\
Admin1$\to$subreg. & 14B--72B/70B & 0.871 [0.810--0.927] & 0.826 [0.735--0.887] & 0.263 & 25\% [12\%--50\%] \\
Admin1$\to$cont. & 0.5B--8B & 0.849 [0.745--0.928] & 0.849 [0.745--0.928] & 0.167 & 89\% [25\%--100\%] \\
Admin1$\to$cont. & 14B--72B/70B & 0.906 [0.679--0.930] & 0.906 [0.679--0.930] & 0.167 & 38\% [12\%--100\%] \\
Country$\to$cont. & 0.5B--8B & 0.894 [0.721--0.942] & 0.894 [0.721--0.942] & 0.167 & 94\% [12\%--100\%] \\
Country$\to$cont. & 14B--72B/70B & 0.881 [0.500--0.934] & 0.881 [0.500--0.934] & 0.167 & 62\% [12\%--100\%] \\
CHP: Place$\to$country & 0.5B--8B & 0.524 [0.340--0.712] & 0.417 [0.226--0.653] & 0.124 & 100\% \\
CHP: Place$\to$country & 14B--72B/70B & 0.632 [0.352--0.725] & 0.506 [0.215--0.668] & 0.124 & 100\% \\
\bottomrule
\end{tabular}

\end{table}

\begin{table}[h]
\caption{\small Large-sample spatial-vs-platial alignment on 5,000 stratified
locations for the Qwen/Llama series.
$r_{\mathrm{spatial}\mid\mathrm{platial}}$ is
the partial Spearman correlation between embedding distance and
geodesic distance after controlling for administrative-tree distance;
$r_{\mathrm{platial}\mid\mathrm{spatial}}$ is the analogous tree-distance correlation after
controlling for geodesic distance. 
$\Delta=r_{\mathrm{platial}\mid\mathrm{spatial}}-
r_{\mathrm{spatial}\mid\mathrm{platial}}$;
small magnitudes should be read as relative geometry descriptors.}
\label{tab:large_tree_geometry}
\centering
\footnotesize
\setlength{\tabcolsep}{4pt}
\begin{tabular}{lrrrr}
\toprule
Model & Size & $r_{S|P}\uparrow$ & $r_{P|S}\uparrow$ & $\Delta$ platial $\uparrow$ \\
\midrule
Qwen-2.5-0.5B & 0.5B & 0.056 & 0.005 & -0.051 \\
Qwen-2.5-1.5B & 1.5B & 0.046 & 0.004 & -0.042 \\
Qwen-2.5-3B & 3B & 0.051 & 0.003 & -0.048 \\
Qwen-2.5-7B & 7B & 0.077 & 0.033 & -0.044 \\
Qwen-2.5-14B & 14B & 0.077 & 0.013 & -0.065 \\
Qwen-2.5-32B & 32B & 0.108 & 0.018 & -0.090 \\
Qwen-2.5-72B & 72B & 0.098 & 0.032 & -0.066 \\
Qwen3-4B & 4B & 0.009 & 0.013 & +0.004 \\
Qwen3-8B & 8B & 0.004 & 0.007 & +0.004 \\
Qwen3-14B & 14B & -0.013 & 0.018 & +0.031 \\
Qwen3-32B & 32B & 0.022 & -0.008 & -0.030 \\
Llama-3.2-3B & 3B & 0.003 & 0.041 & +0.038 \\
Llama-3.1-8B & 8B & 0.046 & 0.051 & +0.005 \\
Llama-3.1-70B & 70B & 0.031 & 0.047 & +0.016 \\
Llama-2-70B & 70B & -0.024 & 0.046 & +0.070 \\
\bottomrule
\end{tabular}

\end{table}

\subsection{EXTERNAL-FAMILY GPH-30K ROBUSTNESS}
\label{sec:appendix_external_gph}

The main text uses Llama/Qwen as the primary model panel. For
robustness, we also ran the same final-layer GPH-30K coverage and
large-sample geometry protocols on Pythia, OPT, and Mistral
checkpoints below 14B parameters
\citep{biderman2023pythia,zhang2022opt,jiang2023mistral}. These external-family runs are not
used to define the main claims, but they show that broad coordinate
and hierarchy availability is not limited to the Llama/Qwen panel.

\begin{table}[h]
\caption{External-family broad-coverage GPH-30K probes. These Pythia,
OPT, and Mistral runs are robustness checks; the main claims use the
Llama/Qwen panel in Table~\ref{tab:large_hierarchy}.}
\label{tab:large_hierarchy_all}
\centering
\scriptsize
\setlength{\tabcolsep}{3pt}
\begin{tabular}{lrrrrrr}
\toprule
Model & $n$ & Coord $R^2 \uparrow$ & Cont. $\uparrow$ & Subreg. $\uparrow$ & Country $\uparrow$ & Admin1 $\uparrow$ \\
\midrule
Llama-3.2-3B & 30000 & 0.767 & 0.873 & 0.800 & 0.634 & 0.241 \\
Llama-3.1-8B & 30000 & 0.800 & 0.895 & 0.829 & 0.672 & 0.257 \\
Mistral-7B & 30000 & 0.773 & 0.880 & 0.808 & 0.653 & 0.250 \\
OPT-1.3B & 30000 & 0.561 & 0.754 & 0.628 & 0.462 & 0.175 \\
OPT-2.7B & 30000 & 0.617 & 0.783 & 0.662 & 0.497 & 0.198 \\
OPT-6.7B & 30000 & 0.663 & 0.807 & 0.699 & 0.533 & 0.211 \\
Pythia-1B & 30000 & 0.492 & 0.726 & 0.585 & 0.419 & 0.146 \\
Pythia-2.8B & 30000 & 0.589 & 0.781 & 0.652 & 0.482 & 0.177 \\
Pythia-6.9B & 30000 & 0.609 & 0.790 & 0.665 & 0.494 & 0.181 \\
Qwen-2.5-0.5B & 30000 & 0.510 & 0.740 & 0.598 & 0.436 & 0.153 \\
Qwen-2.5-1.5B & 30000 & 0.646 & 0.812 & 0.696 & 0.519 & 0.193 \\
Qwen-2.5-3B & 30000 & 0.698 & 0.838 & 0.735 & 0.553 & 0.209 \\
Qwen-2.5-7B & 30000 & 0.735 & 0.854 & 0.760 & 0.581 & 0.225 \\
Qwen3-4B & 30000 & 0.626 & 0.808 & 0.698 & 0.532 & 0.200 \\
Qwen3-8B & 30000 & 0.690 & 0.838 & 0.740 & 0.573 & 0.217 \\
\bottomrule
\end{tabular}

\end{table}

\begin{table}[h]
\caption{External-family large-sample metric-spatial versus
hierarchical-platial geometry. These runs use the same 5,000-location,
one-million-pair protocol as Table~\ref{tab:large_tree_geometry}.}
\label{tab:large_tree_geometry_all}
\centering
\scriptsize
\setlength{\tabcolsep}{3pt}
\begin{tabular}{lrrrrr}
\toprule
Model & $n$ loc. & $n$ pairs & $r_{\mathrm{spatial}\mid\mathrm{platial}}\uparrow$ & $r_{\mathrm{platial}\mid\mathrm{spatial}}\uparrow$ & $\Delta$ platial $\uparrow$ \\
\midrule
Llama-3.2-3B & 5000 & 1000000 & 0.003 & 0.041 & 0.038 \\
Llama-3.1-8B & 5000 & 1000000 & 0.046 & 0.051 & 0.005 \\
Mistral-7B & 5000 & 1000000 & -0.010 & 0.054 & 0.063 \\
OPT-1.3B & 5000 & 1000000 & -0.004 & 0.037 & 0.041 \\
OPT-2.7B & 5000 & 1000000 & -0.002 & 0.038 & 0.040 \\
OPT-6.7B & 5000 & 1000000 & -0.015 & 0.037 & 0.052 \\
Pythia-1B & 5000 & 1000000 & -0.029 & 0.029 & 0.059 \\
Pythia-2.8B & 5000 & 1000000 & -0.012 & 0.035 & 0.047 \\
Pythia-6.9B & 5000 & 1000000 & -0.006 & 0.037 & 0.042 \\
Qwen-2.5-0.5B & 5000 & 1000000 & 0.056 & 0.005 & -0.051 \\
Qwen-2.5-1.5B & 5000 & 1000000 & 0.046 & 0.004 & -0.042 \\
Qwen-2.5-3B & 5000 & 1000000 & 0.051 & 0.003 & -0.048 \\
Qwen-2.5-7B & 5000 & 1000000 & 0.077 & 0.033 & -0.044 \\
Qwen3-4B & 5000 & 1000000 & 0.009 & 0.013 & 0.004 \\
Qwen3-8B & 5000 & 1000000 & 0.004 & 0.007 & 0.004 \\
\bottomrule
\end{tabular}

\end{table}

\subsection{HGCD FULL BENCHMARK DETAILS}
\label{sec:appendix_hgcd_details}

The pair typology, counts and distance ranges and the conflict-pair tests
are given in Appendix~\ref{sec:appendix_hgcd_conflict}.
\paragraph{Dataset splits.} All $318$ locations are used as a single
diagnostic set; we do not train/test split the HGCD benchmark itself.
The benchmark is used for distance-geometry diagnostics rather than trained classifier probes.

\paragraph{Release.} On publication we will release an anonymised
repository containing the GPH-30K records, HGCD locations and conflict
pairs, experiment scripts, figure/table-generation scripts, cached
result JSONs, and the PPMI--SVD artifacts used for the corpus
baselines. The repository will include dataset cards and audit scripts
for the released geographic records.

\subsection{PROBE PROTOCOL DETAILS}
\label{sec:appendix_probe_protocol}

\begin{figure}[h]
\centering
\includegraphics[width=0.95\linewidth]{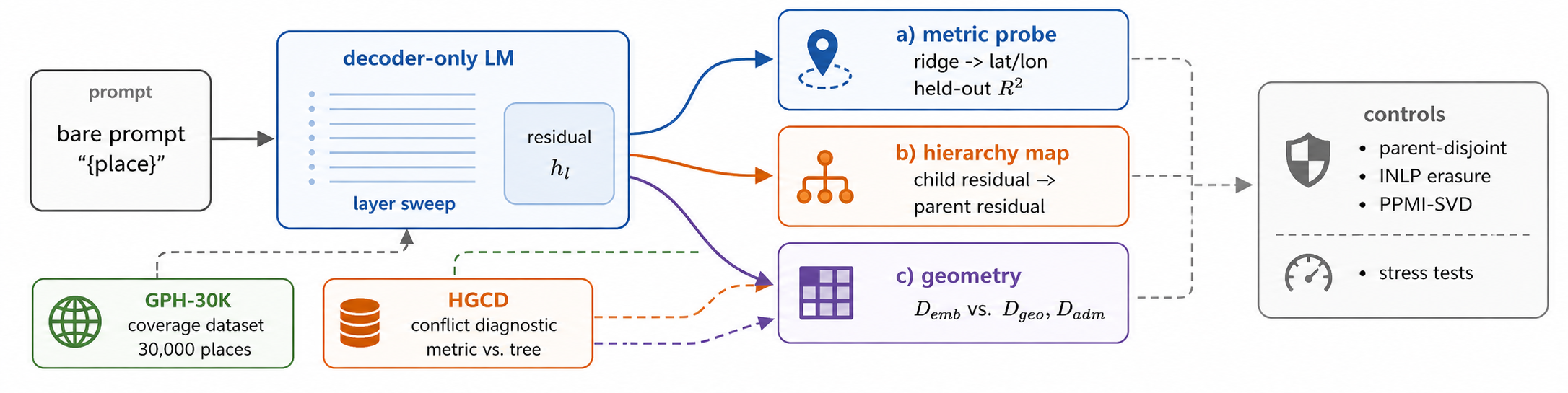}
\caption{Measurement protocol. From parent-free place prompts, we
extract layer-wise residual-stream activations and apply three
decoder-independent readouts: metric coordinate probes, child-to-parent
hierarchy maps, and distance-matrix geometry. Parent-disjoint recovery,
selective INLP erasure, and PPMI--SVD co-occurrence baselines serve as
controls on the hierarchy interpretation.}
\label{fig:method_schematic}
\end{figure}

An overview of the measurement protocol is shown in Figure \ref{fig:method_schematic}.

\textbf{GPH-30K hierarchy probes.} The broad-coverage GPH-30K probes
use $5$-fold stratified cross-validation on 30,000 locations.
Coordinate targets use ridge regression on raw latitude and longitude
with train-fold standardization of inputs and targets; in the reported
main runs the ridge penalty is set to the hidden dimension
(\texttt{--ridge-alpha -1}). Continent and subregion label probes use
all classes. Country and admin1 probes require at least $20$ and $10$
examples per class, respectively, yielding $168$ country classes and
$728$ admin1 classes in the main table. Label probes use train-fit
input standardization, train-fit PCA with $128$ components, and a ridge
classifier with $\alpha=1.0$. These flat probes are used only to
establish availability of hierarchy labels.

\textbf{Layer-wise hierarchy-edge recovery.} For each adjacent tree
edge type (place$\to$admin1, admin1$\to$country,
country$\to$subregion, subregion$\to$continent), and for the
non-adjacent ancestor edges in Table~\ref{tab:hierarchy_ancestor_depth},
we cache bare-prompt residuals for all child nodes and all candidate
parent nodes at the nearest transformer block outputs to a $12.5\%$
relative-depth grid. Node prompts are parent-free: a place node is
prompted by the place name, an admin1 node by the admin1 name alone, a
country node by the country name, and so on. Within each fold, child
residuals are standardized and reduced with train-fit PCA using up to
$256$ components, then a ridge map with $\alpha=10.0$ is fit from child
residuals to standardized corresponding parent residuals. The predicted
parent vector is inverse-transformed back to the parent residual space.
Target parent residuals are standardized but not PCA-reduced. At test
time, the mapped child vector is scored by cosine similarity against
the raw candidate parent residuals. We report both global
retrieval among all parents at that tree depth and context-conditioned
retrieval among sibling candidates (e.g., admin1 candidates within the
same country). For the CHP diagnostic, we fit
place$\to$admin1 and admin1$\to$country maps separately inside each
fold, compose their predictions, and retrieve countries from the
resulting vector. Emergence is the first sampled depth where
chance-normalized conditional retrieval reaches $90\%$ of that
model's best sampled value. No decoder vocabulary, first-token country
label, or unembedding row is used in this evaluation.

\subsection{ADMIN-DISTANCE WEIGHTING SENSITIVITY}
\label{sec:appendix_e33}

The default HGCD administrative distance uses
$(w_{\text{country}}, w_{\text{state}}, w_{\text{county}}) = (1.0, 0.5, 0.25)$.
To check that the spatial-dominance dbRDA conclusion does not depend
on this choice, we re-run the variance-partition analysis on all $4$
models under $5$ schemes:

\begin{table}[h]
\caption{HGCD administrative-distance weighting sensitivity. Entries
are dbRDA $\Delta R^2$ values; negative values indicate stronger
metric-spatial than hierarchical-platial alignment.}
\label{tab:admin_distance_weighting}
\centering
\footnotesize
\setlength{\tabcolsep}{5pt}
\begin{tabular}{l c c c c}
\toprule
\textbf{Scheme} & \multicolumn{4}{c}{\textbf{dbRDA $\Delta R^2$ (platial $\uparrow$, spatial $\downarrow$)}} \\
\cmidrule(lr){2-5}
 & Llama-2-7B & Llama-3.1-8B & Mistral-7B & Qwen-2.5-7B \\
\midrule
default    $(1.00, 0.50, 0.25)$ & $-0.035$ & $-0.060$ & $-0.045$ & $-0.039$ \\
uniform    $(1.00, 1.00, 1.00)$ & $-0.276$ & $-0.264$ & $-0.210$ & $-0.223$ \\
country-only $(1.00, 0.00, 0.00)$ & $-0.036$ & $-0.060$ & $-0.045$ & $-0.039$ \\
state-only $(0.00, 1.00, 0.00)$ & $-0.283$ & $-0.271$ & $-0.208$ & $-0.223$ \\
heavy-country $(1.00, 0.25, 0.05)$ & $-0.036$ & $-0.060$ & $-0.045$ & $-0.039$ \\
\bottomrule
\end{tabular}
\end{table}
$\Delta R^2$ values; negative = spatial dominant. All 20 cells
(4 models $\times$ 5 schemes) are negative.

\textbf{The sign of $\Delta R^2$ is negative (spatial dominant) under
\emph{every} weighting scheme on \emph{every} model tested.} Effect
sizes vary: default and heavy-country give $\Delta R^2 \in [-0.060, -0.035]$,
uniform and state-only give $\Delta R^2 \in [-0.28, -0.21]$ (which
treats any cross-state pair as equally distant). The spatial-dominance
conclusion does not depend on the specific $w_{\text{country}}, w_{\text{state}},
w_{\text{county}}$ choice.

\subsection{IMPLEMENTATION DETAILS}
\label{sec:appendix_impl}

The small and mid-size broad-coverage experiments run on single- or
few-GPU workers with float16/bfloat16 model weights and temporary
HuggingFace caches on local storage. The 70B/72B experiments use
multi-GPU A100 inference with automatic device mapping, fp16/bf16
weights, and offload when needed. Statistical analyses (partial
Spearman, 999-permutation dbRDA, bootstrap CIs,
ridge/ridge-classifier probes) run on CPU after embedding extraction. 

\section{SPATIAL SIGNAL AND GEOMETRY}
\label{sec:appendix_group_spatial}

This block asks whether HGCD contains a recoverable metric-spatial signal,
how broadly the depth profile holds, and how metric spatial and hierarchical platial
geometry are distributed.

\subsection{CORPUS CO-OCCURRENCE HYPOTHESIS: WIKIPEDIA OUTLINK DECAY}
\label{sec:appendix_corpus}

The PPMI--SVD baseline operationalises a corpus-statistical
hypothesis inspired by symmetry-based accounts of representation
geometry \citep{karkada2026symmetry}. If language statistics are
distance-sensitive, then even a shallow embedding built from
place-place co-occurrence should contain metric geography. We test
three predictions on the Wikipedia outlink graph over the $318$ HGCD
articles: linked-place probability should decay with distance; a
PPMI--SVD factorisation should recover coordinate-correlated geometry;
and a degree-preserving rewire should remove that signal.

The Wikipedia outlink graph over the 318 HGCD articles gives the
pair-level indicator $I(\ell_i, \ell_j) = 1$ iff either article links
to the other. This is not a full training-corpus measurement; it is a
benchmark-local sufficiency test of whether a low-order text graph
already carries the latent geography. Across all $50{,}403$ pairs,
$3.19\%$ are linked, with fraction-linked declining monotonically with
log-geodesic distance:

\begin{table}[h]
\caption{Wikipedia outlink probability declines with metric-spatial
distance on HGCD. Bins are formed over pairwise log-geodesic distance.}
\label{tab:wiki_outlink_decay}
\centering
\small
\begin{tabular}{lccc}
\toprule
\textbf{log-km decile} & $\log(d+1)$ range & \# linked / \# pairs & frac.\ linked $\downarrow$ \\
\midrule
0 (nearest)      & $[0, 6.82]$       & $578 / 5041$  & $11.47\%$ \\
1                & $[6.82, 7.57]$    & $326 / 5040$  & $6.47\%$ \\
2                & $[7.57, 8.40]$    & $223 / 5040$  & $4.42\%$ \\
3                & $[8.40, 8.81]$    & $75 / 5040$   & $1.49\%$ \\
4--9 (farthest)  & $[8.81, 9.90]$    & $404 / 30242$ & $\sim 1.3\%$ floor \\
\bottomrule
\end{tabular}
\end{table}

Spearman $\rho(I, \log d_{\mathrm{spatial}}) = -0.14$ at
$p < 10^{-200}$; partial Spearman controlling for administrative-tree
distance is $-0.126$. The outlink indicator also contains
hierarchical signal: partial Spearman with administrative-tree distance
after controlling for geodesic distance is $-0.621$. The PPMI--SVD
factorisation converts these low-order corpus statistics into a
coord-correlated embedding \emph{without} any neural training, with
dbRDA assigning slightly more unique variance to metric distance than
to administrative-tree distance on this conflict set.

\subsection{DEGREE-PRESERVING NULL-GRAPH CONTROL FOR THE PPMI--SVD BASELINE}
\label{sec:appendix_nullgraph}

The decay and PPMI results could still be an artifact of generic graph
topology: some cities may simply have many links, and high-degree nodes
could dominate the SVD. We therefore test the third prediction of the
corpus-statistical hypothesis by preserving each node's degree while
randomising which geographic pairs are linked.

We generate $N_{\mathrm{null}}=50$ null graphs from the observed
$318$-node HGCD outlink graph by repeated double-edge swaps: pick
edges $(a,b)$ and $(c,d)$ uniformly at random and replace with
$(a,c)$ and $(b,d)$ if neither creates a self-loop nor a duplicate
edge. Each null graph preserves each node's degree exactly. For each
null we rebuild the PPMI--SVD ($d=100$) and compute both the dbRDA
$\Delta R^2$ and the 5-fold-CV coord probe $R^2$.

\begin{table}[h]
\caption{Degree-preserving null-graph control for the HGCD
Wikipedia-outlink PPMI--SVD baseline. The real graph preserves
metric-spatial signal; degree-matched rewiring removes it.}
\label{tab:ppmi_null_graph}
\centering
\small
\begin{tabular}{lcc}
\toprule
 & \textbf{real graph} & \textbf{null (mean $\pm$ std, $N=50$)} \\
\midrule
dbRDA $\Delta R^2$ (spatial $\downarrow$)      & $-0.018$ & $-0.002 \pm 0.004$ \\
coord probe $R^2 \uparrow$       & $+0.371$ & $-0.025 \pm 0.009$ \\
\bottomrule
\end{tabular}
\end{table}
{\small one-sided null $p$-values: $p(\text{null } \Delta R^2 \leq \text{real})=0.02$;
$p(\text{null coord }R^2 \geq \text{real})=0$ (none of 50 nulls reach real coord $R^2$).}

This rules out degree-sequence / topology-only explanations of the
PPMI--SVD corpus baseline:
the geodesic correlation is specifically driven by how outlinks are
\emph{placed} in geographic space, not by the coarse connectivity
distribution.

\subsection{GPH-30K PLACE-CONTEXT PPMI--SVD BASELINE}
\label{sec:appendix_gph_context_ppmi}

The HGCD outlink experiment is intentionally local: it asks whether a
real article-link graph over the 318 diagnostic places already
contains metric signal. To test the hierarchical platial side at the same scale
as the main coverage experiments, we build a full GPH-30K
place-context matrix. Rows are the 30,000 GPH-30K places. Context
columns are textual descriptors that geographic discourse routinely
co-occurs with place names: continent, subregion, country, admin1,
and, in the auxiliary variant, timezone and GeoNames feature code.
No latitude, longitude, geohash, distance, or
coordinate-bin tokens are included. We compute PPMI with context
smoothing, take a $d=100$ truncated SVD, and evaluate the resulting
place embeddings with the same coordinate, hierarchy-probe, and
pairwise-geometry analyses used for LLM hidden states.

\begin{table}[h]
\caption{GPH-30K place-context PPMI--SVD baseline. Context fields
include explicit hierarchy descriptors and therefore make this a strong
distributional sufficiency baseline, not a natural-corpus measurement.
$S$ and $P$ denote metric-spatial and hierarchical-platial distance.}
\label{tab:gph_context_ppmi}
\centering
\footnotesize
\setlength{\tabcolsep}{3pt}
\begin{tabular}{lcccccccc}
\toprule
\textbf{Context} & \textbf{Coord. $R^2 \uparrow$} & \textbf{Cont. $\uparrow$} & \textbf{Subreg. $\uparrow$} &
\textbf{Country $\uparrow$} & \textbf{Admin1 $\uparrow$} & $r_{S|P}\uparrow$ & $r_{P|S}\uparrow$ & $\Delta$ platial $\uparrow$ \\
\midrule
Hierarchy & 0.964 & 1.000 & 0.999 & 0.879 & 0.311 & -0.009 & 0.652 & +0.661 \\
Hierarchy+aux & 0.960 & 1.000 & 0.998 & 0.878 & 0.265 & -0.023 & 0.580 & +0.603 \\
\bottomrule
\end{tabular}
\end{table}

The result is deliberately strong but not tautological. Recovering
continent, subregion, country, and admin1 from context fields that
include those descriptors shows that low-order co-occurrence can
represent the full hierarchy at 30K scale. The nontrivial observation
is that the same embeddings recover latitude/longitude with mean
$R^2\approx0.96$ without coordinate tokens. This follows from spatial
autocorrelation in the hierarchy and auxiliary contexts: countries,
subregions, timezones, and feature types occupy
structured regions of the Earth. The pairwise geometry is strongly
tree-dominant, however ($r_{\mathrm{platial}\mid\mathrm{spatial}}\gg
r_{\mathrm{spatial}\mid\mathrm{platial}}$), so this baseline does not replace
the LLM analysis. It shows that a plausible distributional source can
jointly supply hierarchy and approximate metric information, and it
sets up the mediation test below.

\begin{figure}[h]
\centering
\includegraphics[width=\linewidth]{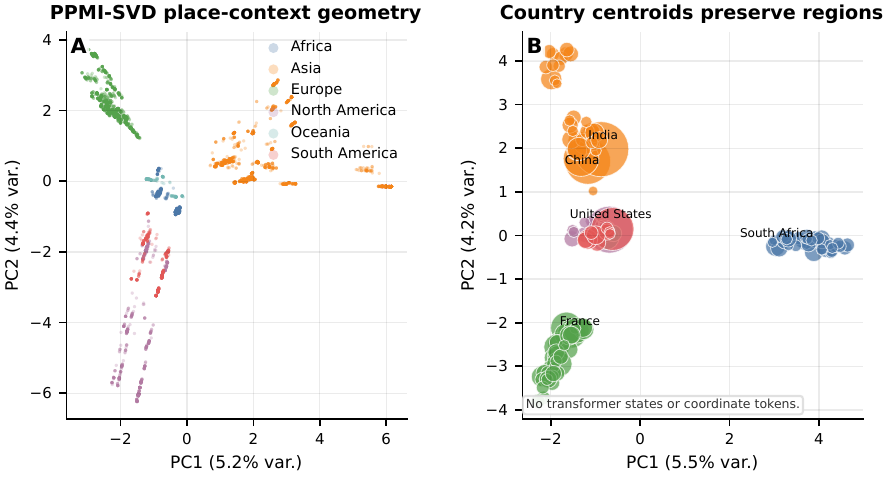}
\caption{PCA view of the GPH-30K place-context PPMI--SVD baseline. The
visualization is not transformer evidence: it uses only explicit
hierarchy and auxiliary context tokens, with no coordinate tokens. It
illustrates why a distributional baseline can recover both hierarchy
regions and approximate metric structure at global scale.}
\label{fig:context_pca}
\end{figure}

\subsection{CO-OCCURRENCE MEDIATION PROTOCOL FOR HIDDEN-STATE GEOMETRY}
\label{sec:appendix_cooc_mediation}

The next mediation-style analysis asks whether a GPH-30K
co-occurrence distance explains the same hidden-state geometry
attributed to metric and tree distance. For each checkpoint, the
protocol samples 1,500 GPH-30K locations, extracts final-layer
last-token hidden states under the bare place prompt, samples 500,000
pairs, and fits rank-regression models of pairwise hidden-state
distance:
\[
D_{\mathrm{emb}}\sim D_{\mathrm{spatial}}+D_{\mathrm{platial}},
\qquad
D_{\mathrm{emb}}\sim D_{\mathrm{spatial}}+D_{\mathrm{platial}}+D_{\mathrm{cooc}},
\]
where $D_{\mathrm{cooc}}$ is cosine distance in the
Hierarchy+aux PPMI--SVD embedding from
Appendix~\ref{sec:appendix_gph_context_ppmi}. Unique terms are
computed by comparing the full model to a model with that predictor
removed.
This section is a protocol specification and exploratory analysis
rather than load-bearing evidence. The no-coordinate PPMI baselines
above already establish the key distributional point: shallow context
statistics can recover the hierarchy and approximate coordinates at
GPH-30K scale. The mediation regression is useful for future
model-specific origin claims, but we do not use it to support the
paper's central coexistence claim because it is descriptive and its
overall distance-regression $R^2$ values are small.

\subsection{LAYER-WISE AND FAMILY ROBUSTNESS SUMMARIES}
\label{sec:appendix_layer_family_summary}

The main adjacent-edge depth summary is Table~\ref{tab:hierarchy_edge_depth},
and the main visual layer-wise result for non-adjacent ancestors is
Figure~\ref{fig:ancestor_layerwise_new}. Together they show that
hierarchy edges do not share a single trajectory. Across the
Qwen/Llama series, country$\to$subregion is usually available early,
admin1$\to$country is late and often final-layer strongest, and
place$\to$admin1 is weak even when the coarser hierarchy is recovered.
The pattern is stable as the model set expands from small/mid
checkpoints to 70B/72B models: place$\to$admin1 remains the hardest
adjacent edge, while non-adjacent coarse ancestors are recoverable
through SAP. This supports the hierarchy-as-relations interpretation
while bounding it: the relation is strongest for middle/coarse edges
and weakest for fine local administrative assignment.

The final-layer geometry result in Table~\ref{tab:large_tree_geometry}
adds a separate family/generation observation. Qwen-2.5 checkpoints
have negative $\Delta$ throughout the tested 0.5B--72B scale,
indicating a more spatial-leaning final-layer geometry. Llama-2-70B
and Llama-3.1-70B are more platial/mixed, and Qwen3 changes from
near-balanced at 4B/8B to mildly platial at 14B and mildly spatial at
32B. We do not claim this is a causal scaling law, because the panel
mixes model families and training generations. We report it as a
descriptive finding that broader model coverage made visible: linear
coordinate and hierarchy availability can coexist with different
dominant final-layer geometries.

External-family Pythia, OPT, and Mistral runs are reported in
Appendix~\ref{sec:appendix_external_gph}. They are used only as robustness
checks; the main claims are defined on the Llama/Qwen panel.

\subsection{FINAL-LAYER CONFLICT-SET REPRESENTATIONS ON HGCD}
\label{sec:appendix_HGCD_finallayer}

\begin{table}[h]
\vspace{-1em}
\caption{\small Final-layer conflict-set representations on HGCD under bare
place-name prompts for the Qwen/Llama series. Negative $\Delta r$
indicates stronger alignment with metric distance than platial-tree
distance after controlling for the other matrix. Llama-2-7B and
Llama-2-13B are HGCD-only diagnostic references, not full GPH-series
runs.}
\label{tab:hgcd_conflict_geometry}
\centering
\footnotesize
\setlength{\tabcolsep}{3pt}
{\begin{tabular}{llrrrl}
\toprule
Model & Role & $r_{S|P}\uparrow$ & $r_{P|S}\uparrow$ & $\Delta r$ platial $\uparrow$ & Emphasis \\
\midrule
Qwen-2.5-0.5B & GPH series & 0.111 & 0.043 & -0.068 & spatial \\
Qwen-2.5-1.5B & GPH series & 0.125 & 0.067 & -0.058 & spatial \\
Qwen-2.5-3B & GPH series & 0.136 & 0.058 & -0.078 & spatial \\
Qwen-2.5-7B & GPH series & 0.116 & 0.082 & -0.034 & spatial \\
Qwen-2.5-14B & GPH series & 0.126 & 0.044 & -0.082 & spatial \\
Qwen-2.5-32B & GPH series & 0.142 & 0.062 & -0.079 & spatial \\
Qwen-2.5-72B & GPH series & 0.103 & 0.113 & +0.010 & mixed \\
Qwen3-4B & GPH series & 0.096 & -0.012 & -0.108 & spatial \\
Qwen3-8B & GPH series & 0.057 & 0.018 & -0.039 & spatial \\
Qwen3-14B & GPH series & 0.060 & 0.019 & -0.041 & spatial \\
Qwen3-32B & GPH series & 0.055 & 0.001 & -0.054 & spatial \\
Llama-2-7B & HGCD ref. & 0.174 & 0.045 & -0.130 & spatial \\
Llama-2-13B & HGCD ref. & 0.057 & 0.132 & +0.075 & placial \\
Llama-2-70B & GPH series & 0.084 & 0.128 & +0.044 & placial \\
Llama-3.2-3B & GPH series & 0.155 & 0.073 & -0.082 & spatial \\
Llama-3.1-8B & GPH series & 0.157 & 0.111 & -0.047 & spatial \\
Llama-3.1-70B & GPH series & 0.135 & 0.144 & +0.009 & mixed \\
\bottomrule
\end{tabular}
}
\vspace{-1em}
\end{table}

\subsection{PER-MODEL HIERARCHY PCA VIEWS}
\label{sec:appendix_hierarchy_pca_models}

\begin{figure}[h]
\centering
\includegraphics[width=\linewidth]{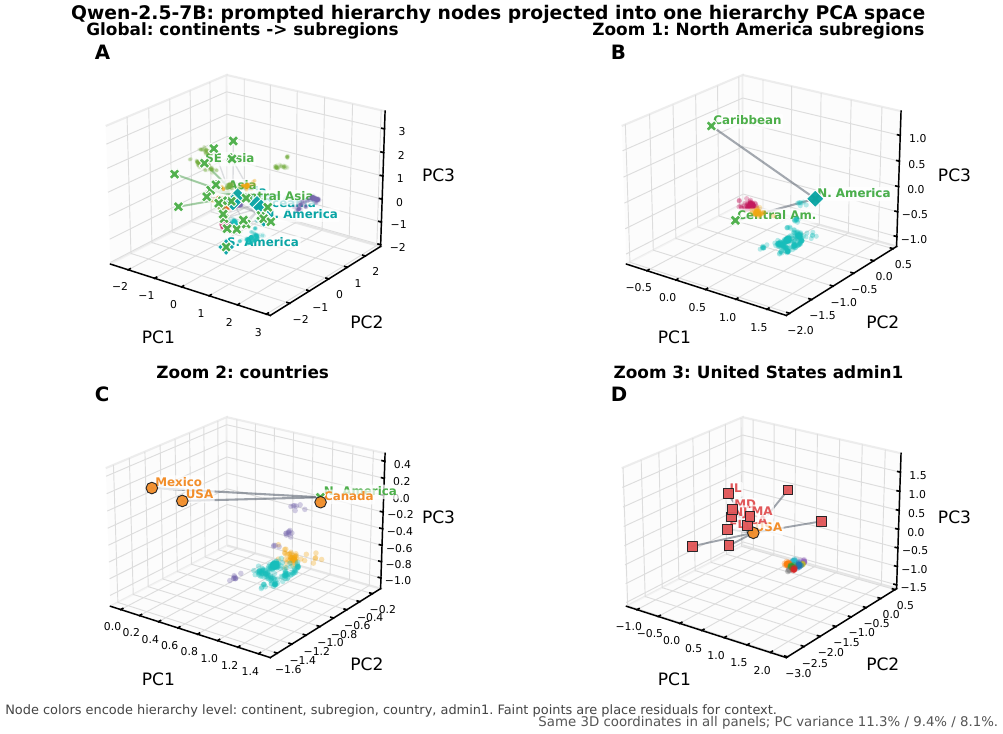}
\caption{A three-dimensional view of the same hierarchical platial signal using
actual prompted hierarchy nodes rather than place centroids. We fit
one-vs-rest ridge classifiers for every available ancestor tier in the
GPH-30K administrative tree, balance the classifier blocks for
continent, subregion, country, and admin1, take the top-$32$ right
singular vectors of the stacked classifier matrix, and PCA-reduce the
resulting hierarchy subspace to three dimensions. Faint points are
GPH-30K place residuals from Qwen-2.5-7B. Colored markers are hidden states
from bare prompts for hierarchy labels themselves (e.g.,
\textit{Asia}, \textit{Central Asia}, \textit{United States}, and
\textit{California, United States}), and line segments are parent-child
edges in the GPH-30K tree. The panels progressively zoom from global
continent-to-subregion structure to North American subregions, then to
North American countries, and finally to US admin1 nodes.}
\label{fig:hierarchy_pca_3d}
\end{figure}

\begin{figure}[p]
\centering
\includegraphics[width=\linewidth]{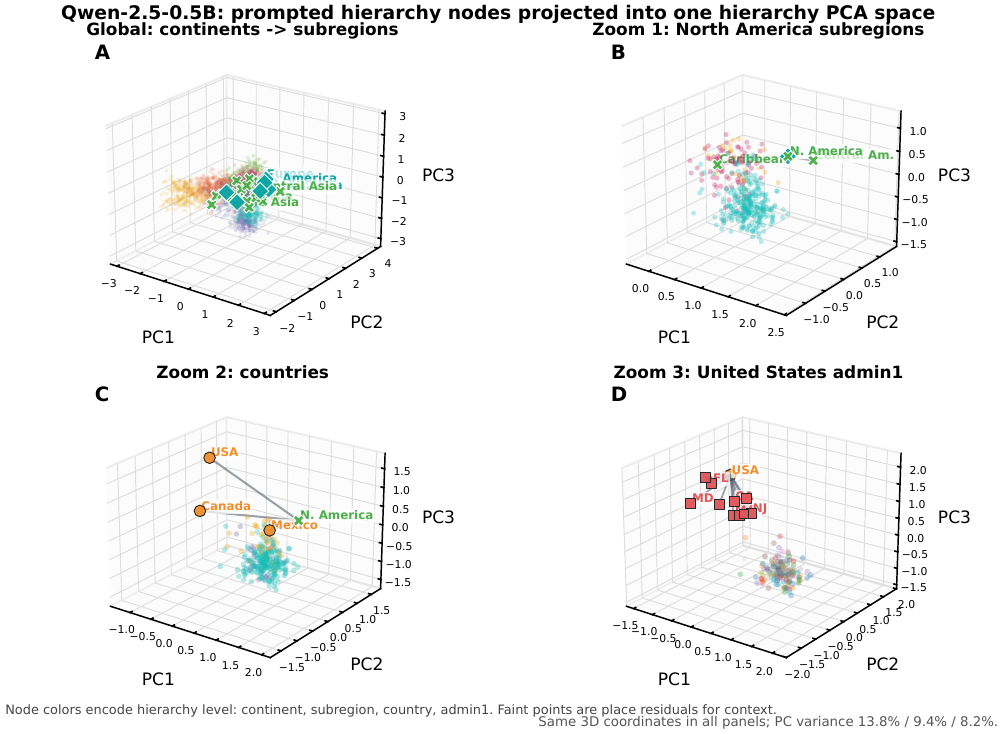}
\caption{Hierarchy-PCA view for Qwen-2.5-0.5B. The construction is
identical to Figure~\ref{fig:hierarchy_pca_3d}: prompted hierarchy
nodes are projected into a model-specific hierarchy subspace and shown
with progressively narrower geographic zooms.}
\label{fig:appendix_hier_pca_qwen25_05b}
\end{figure}

\begin{figure}[p]
\centering
\includegraphics[width=\linewidth]{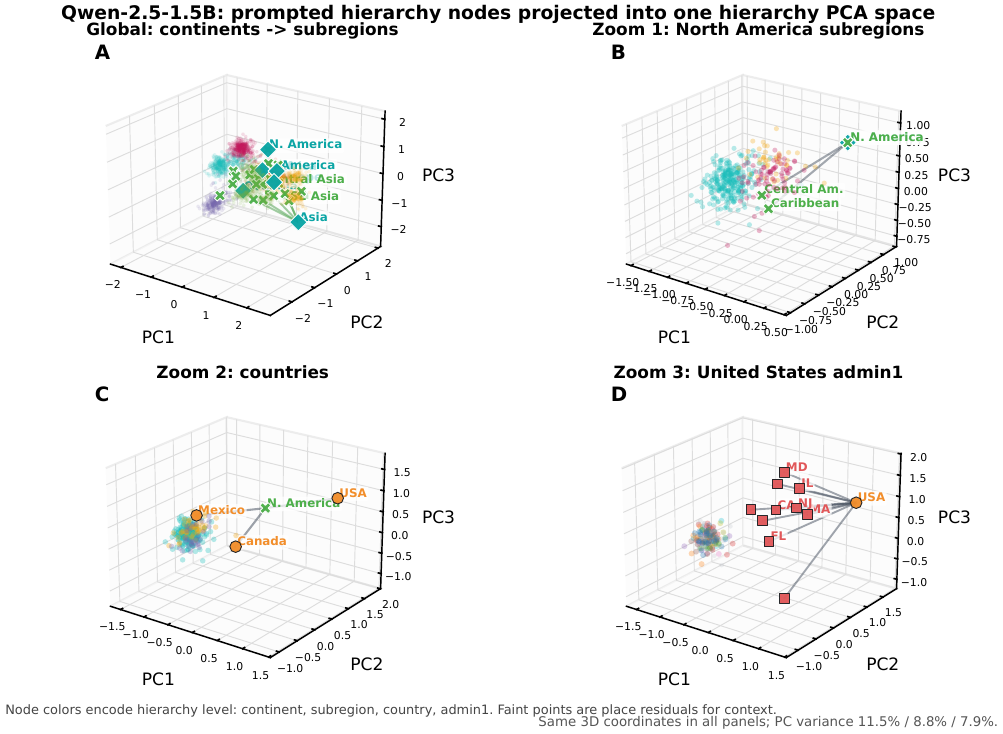}
\caption{Hierarchy-PCA view for Qwen-2.5-1.5B.}
\label{fig:appendix_hier_pca_qwen25_15b}
\end{figure}

\begin{figure}[p]
\centering
\includegraphics[width=\linewidth]{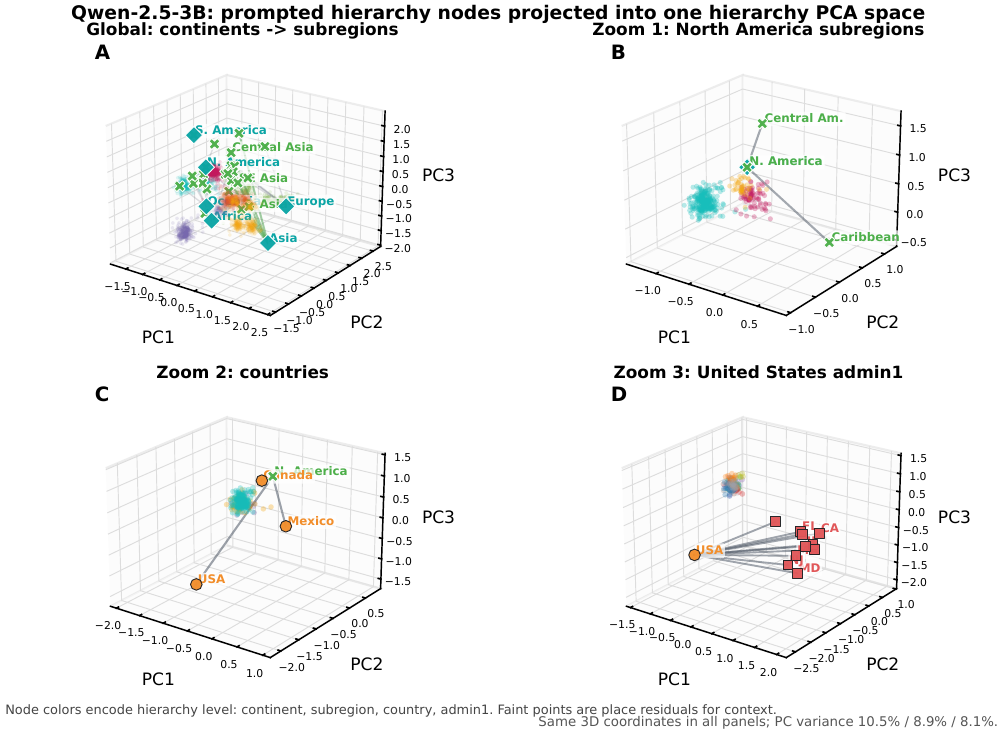}
\caption{Hierarchy-PCA view for Qwen-2.5-3B.}
\label{fig:appendix_hier_pca_qwen25_3b}
\end{figure}

\begin{figure}[p]
\centering
\includegraphics[width=\linewidth]{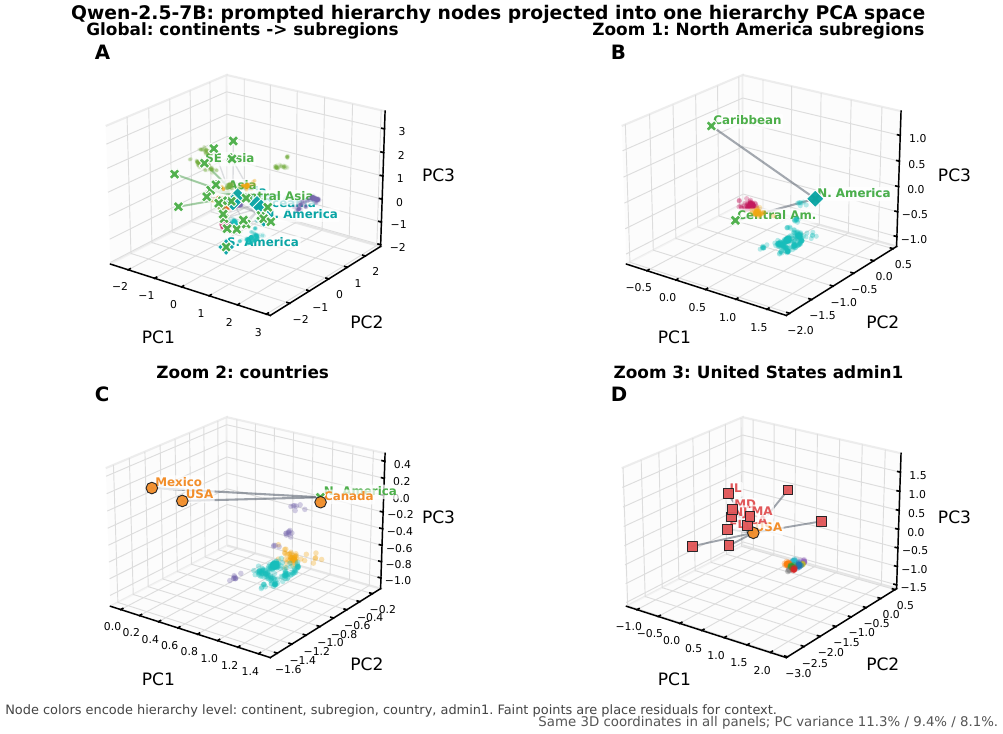}
\caption{Hierarchy-PCA view for Qwen-2.5-7B.}
\label{fig:appendix_hier_pca_qwen25_7b}
\end{figure}

\begin{figure}[p]
\centering
\includegraphics[width=\linewidth]{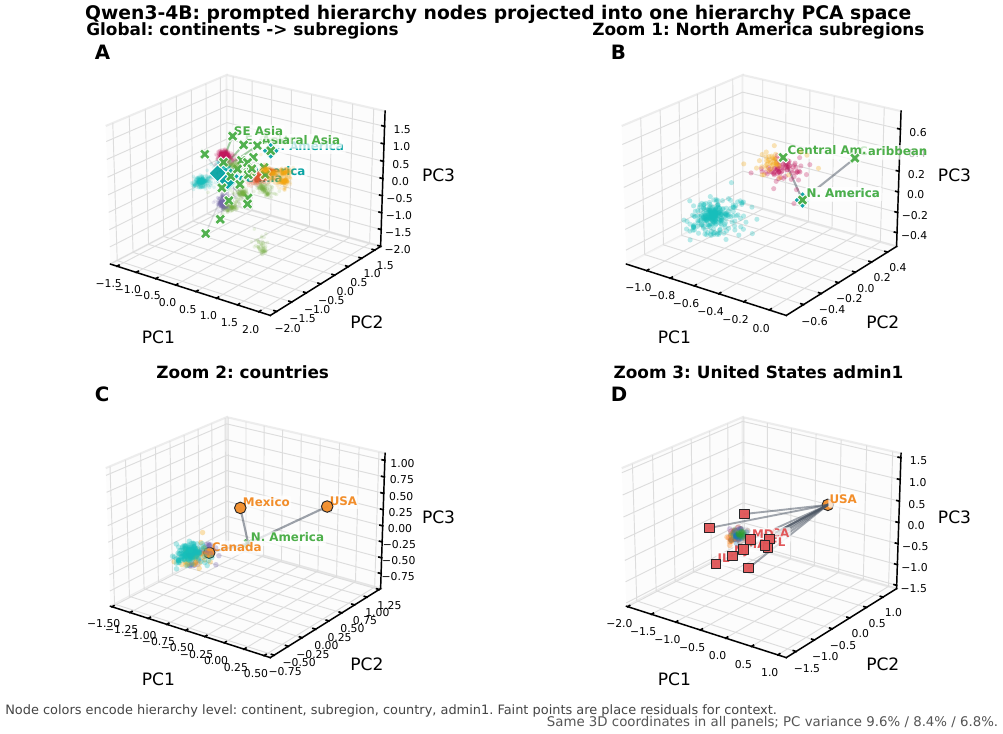}
\caption{Hierarchy-PCA view for Qwen3-4B.}
\label{fig:appendix_hier_pca_qwen3_4b}
\end{figure}

\begin{figure}[p]
\centering
\includegraphics[width=\linewidth]{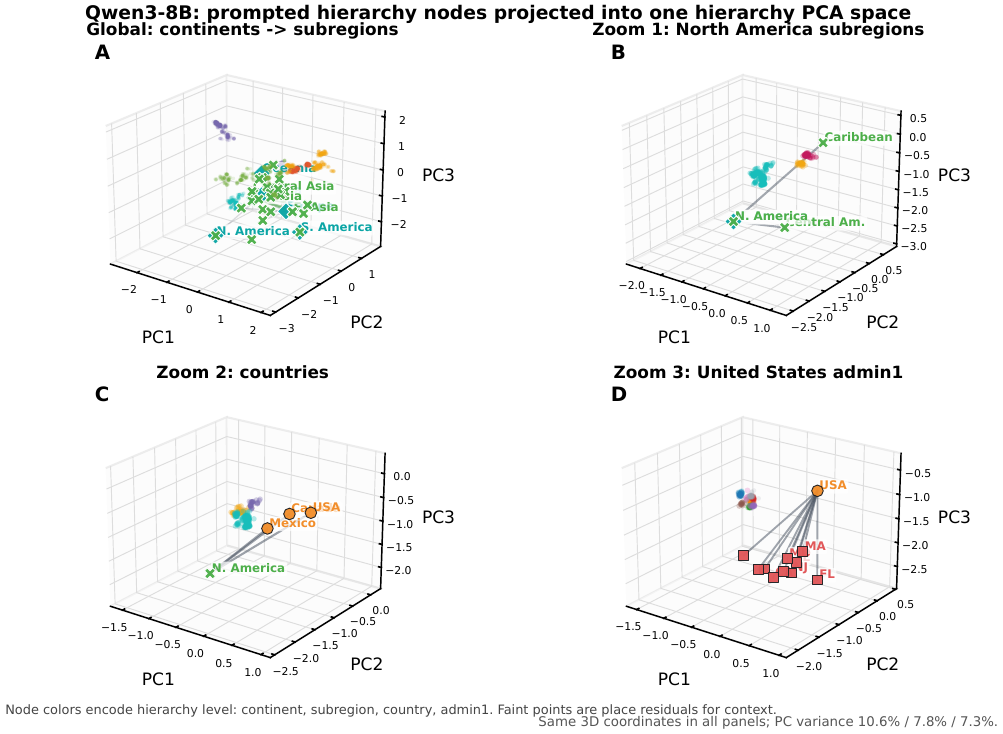}
\caption{Hierarchy-PCA view for Qwen3-8B.}
\label{fig:appendix_hier_pca_qwen3_8b}
\end{figure}

\begin{figure}[p]
\centering
\includegraphics[width=\linewidth]{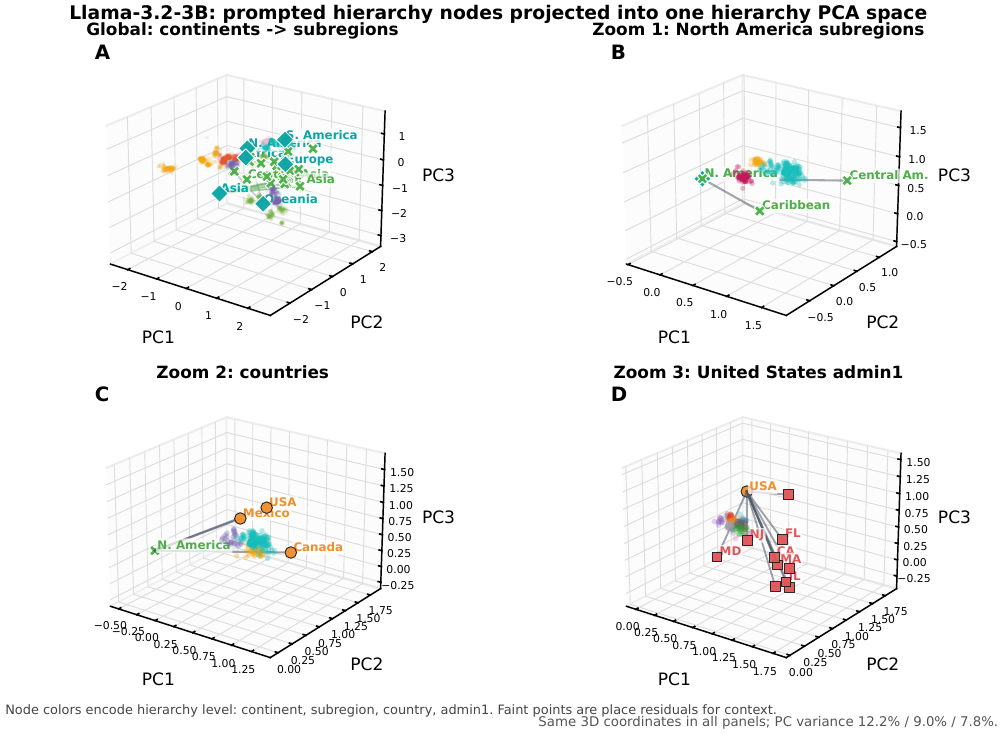}
\caption{Hierarchy-PCA view for Llama-3.2-3B.}
\label{fig:appendix_hier_pca_llama32_3b}
\end{figure}

\begin{figure}[p]
\centering
\includegraphics[width=\linewidth]{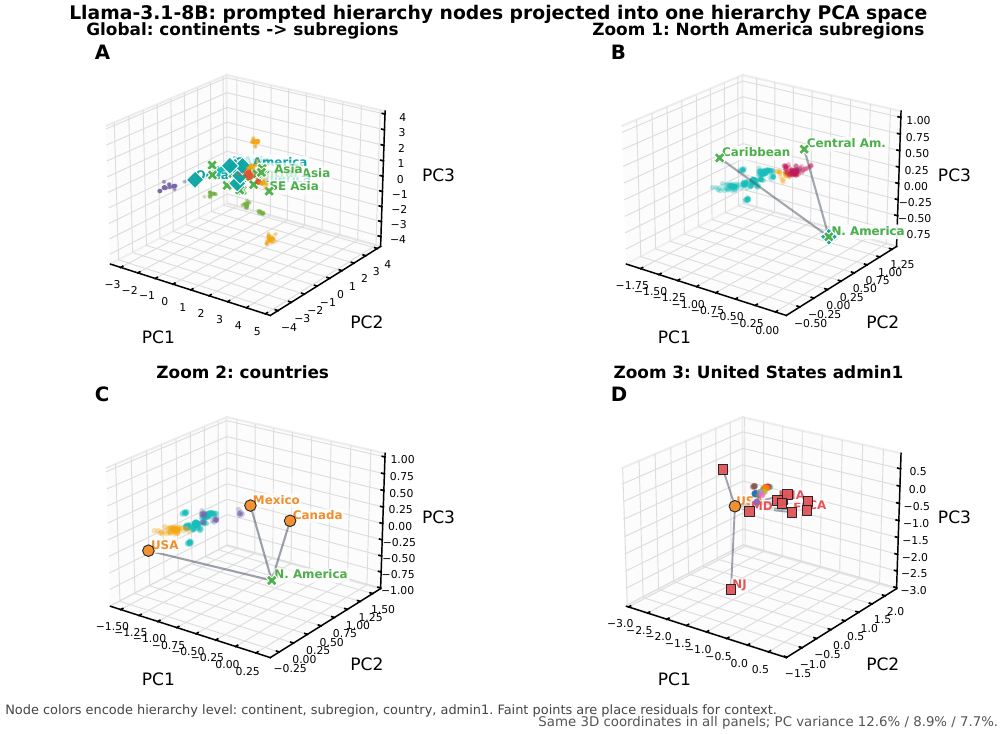}
\caption{Hierarchy-PCA view for Llama-3.1-8B.}
\label{fig:appendix_hier_pca_llama31_8b}
\end{figure}

\begin{figure}[p]
\centering
\includegraphics[width=\linewidth]{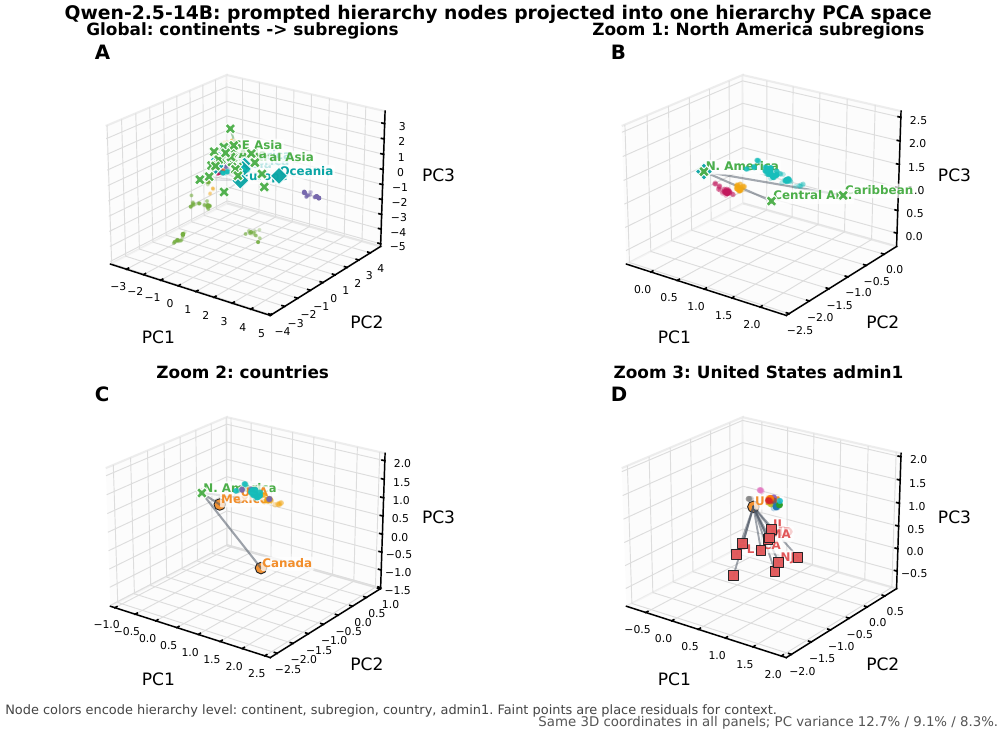}
\caption{Hierarchy-PCA view for Qwen-2.5-14B.}
\label{fig:appendix_hier_pca_qwen25_14b}
\end{figure}

\begin{figure}[p]
\centering
\includegraphics[width=\linewidth]{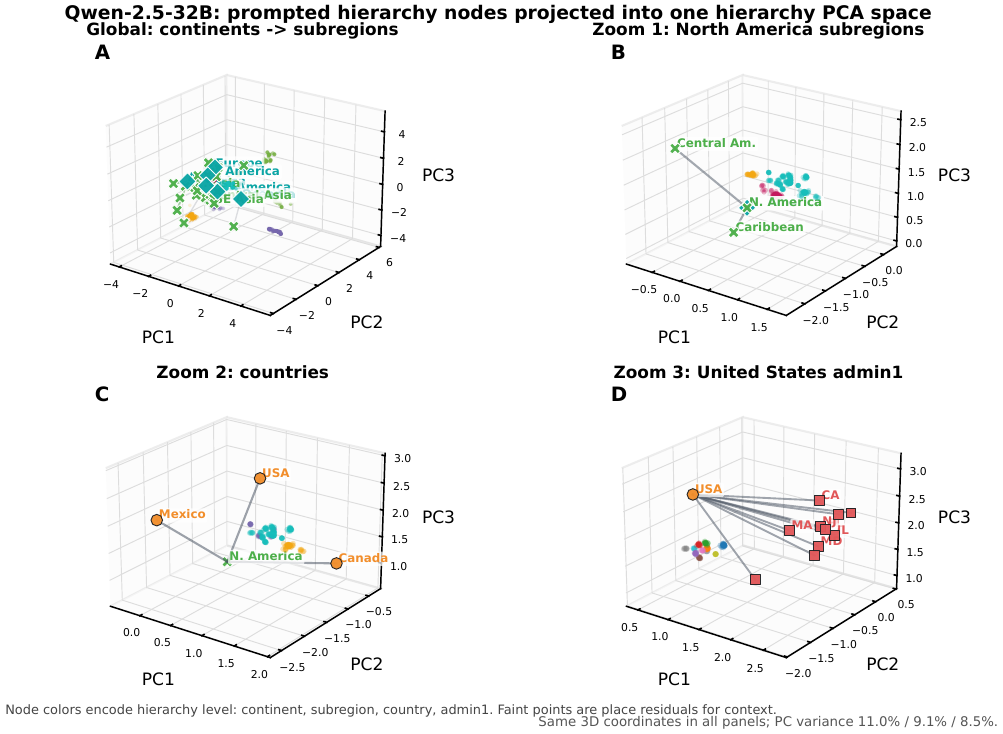}
\caption{Hierarchy-PCA view for Qwen-2.5-32B.}
\label{fig:appendix_hier_pca_qwen25_32b}
\end{figure}

\begin{figure}[p]
\centering
\includegraphics[width=\linewidth]{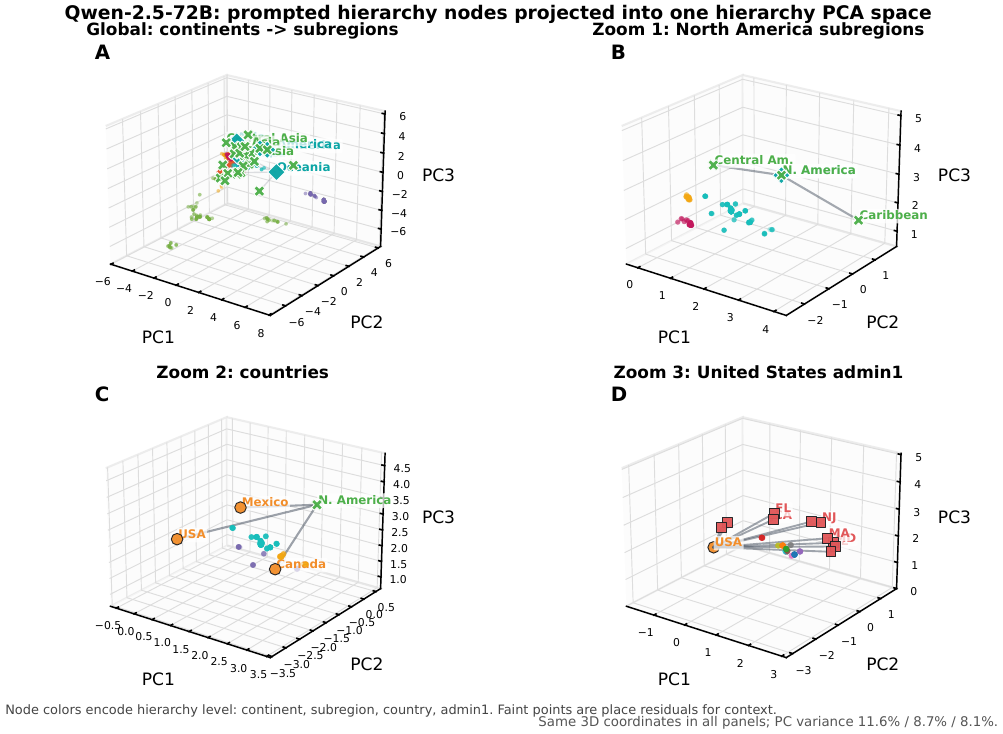}
\caption{Hierarchy-PCA view for Qwen-2.5-72B.}
\label{fig:appendix_hier_pca_qwen25_72b}
\end{figure}

\begin{figure}[p]
\centering
\includegraphics[width=\linewidth]{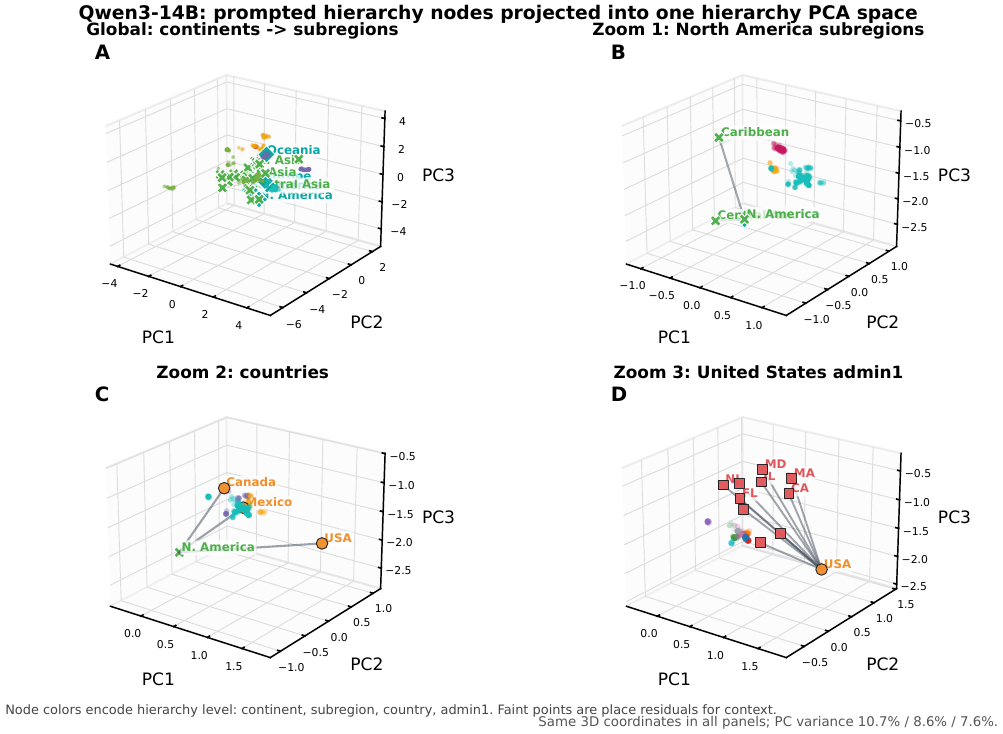}
\caption{Hierarchy-PCA view for Qwen3-14B.}
\label{fig:appendix_hier_pca_qwen3_14b}
\end{figure}

\begin{figure}[p]
\centering
\includegraphics[width=\linewidth]{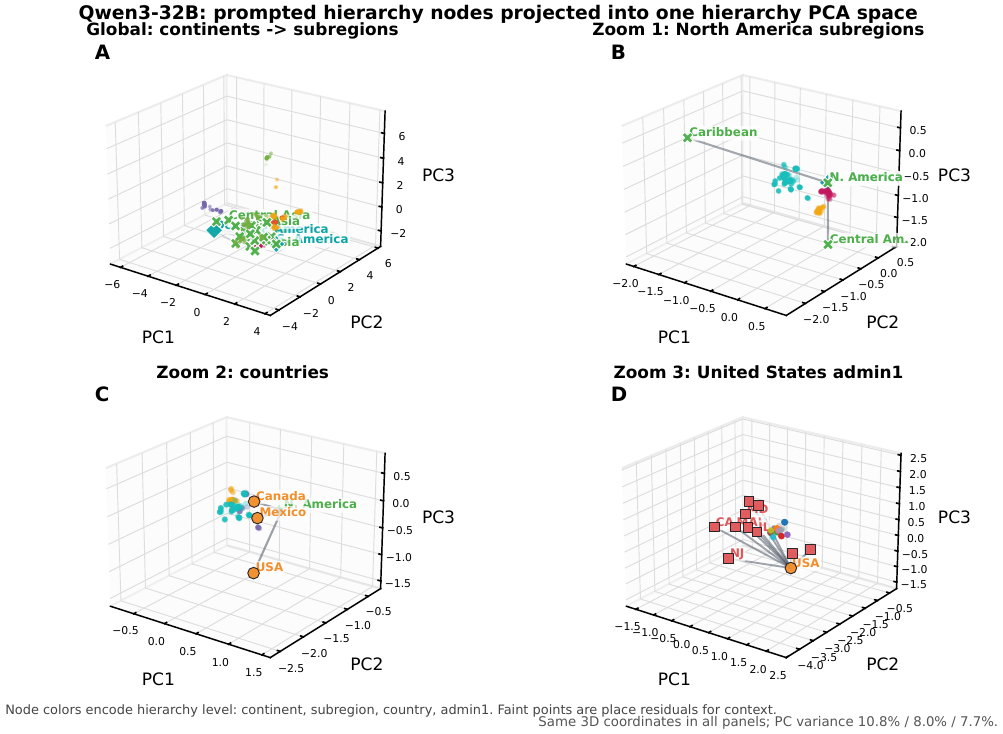}
\caption{Hierarchy-PCA view for Qwen3-32B.}
\label{fig:appendix_hier_pca_qwen3_32b}
\end{figure}

\begin{figure}[p]
\centering
\includegraphics[width=\linewidth]{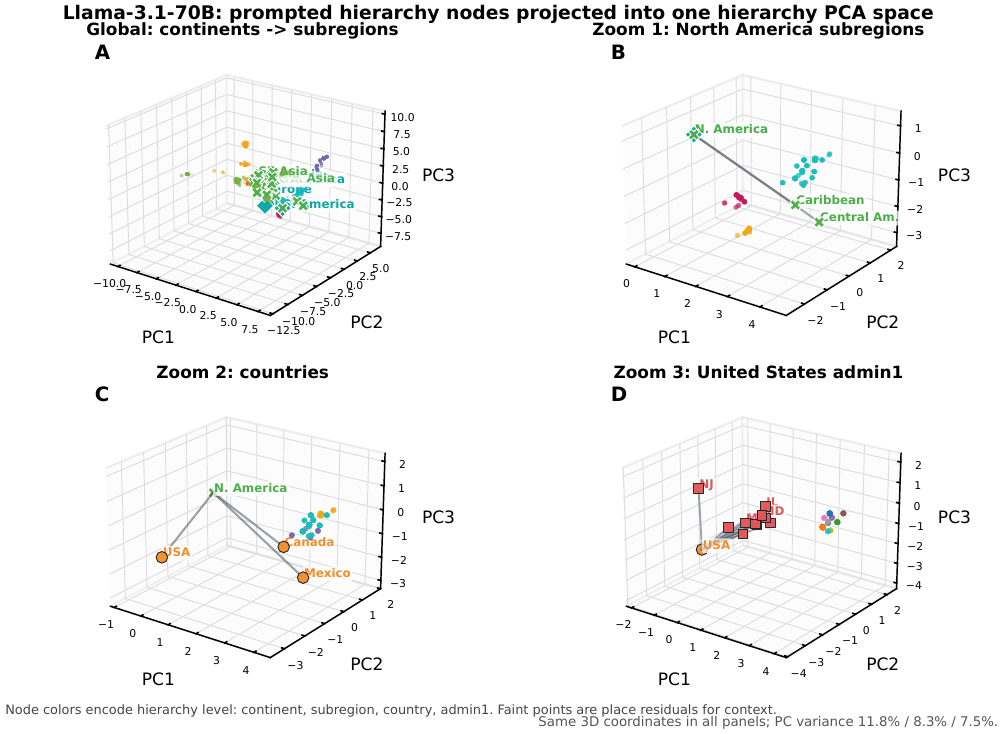}
\caption{Hierarchy-PCA view for Llama-3.1-70B.}
\label{fig:appendix_hier_pca_llama31_70b}
\end{figure}

\begin{figure}[h]
\centering
\includegraphics[width=\linewidth]{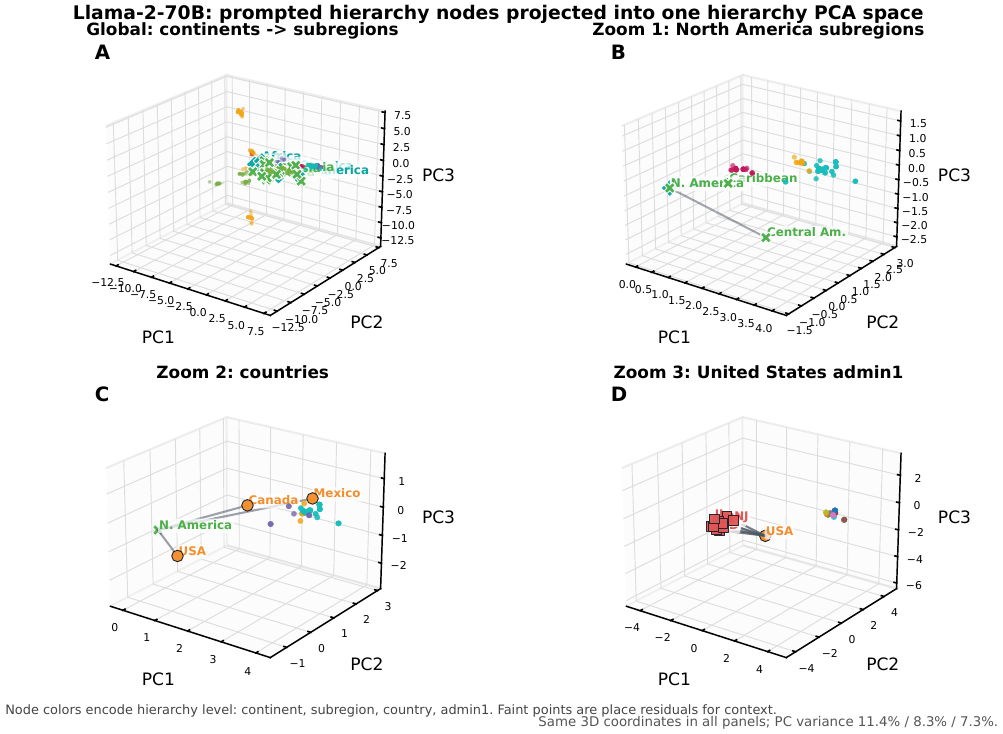}
\caption{Hierarchy-PCA view for Llama-2-70B.}
\label{fig:appendix_hier_pca_llama2_70b}
\end{figure}

Figure~\ref{fig:hierarchy_pca_3d}--\ref{fig:appendix_hier_pca_llama2_70b}
show the representative hierarchy-PCA
views for the Qwen/Llama checkpoints with cached hierarchy3D
coordinates, including the new 14B--72B/70B models. Each figure uses actual prompted hierarchy
nodes, the same four-panel zoom sequence, and the same visual encoding
as the main figure; only the model residuals and fitted hierarchy
subspace differ.

\section{HIERARCHY ROBUSTNESS AND SCOPE}
\label{sec:appendix_hierarchy_scope}

This final appendix block keeps only the robustness checks that directly
bound the main hierarchy claim. It does not use decoder-token readouts or
output-basis interventions (the only decoder readout in the paper is the label-prediction curve of Figure~\ref{fig:hgcd_conflict}A).

\subsection{QWEN/LLAMA SERIES PROTOCOL AND PARENT-HELD-OUT GENERALIZATION}
\label{sec:appendix_e25}

The model-coverage experiments in this paper are deliberately centered
on open-weight Qwen/Llama series checkpoints so that family,
generation, and scale can be compared under one protocol. The main
GPH-30K series spans Qwen-2.5 from 0.5B to 72B, Qwen3 from 4B to
32B, and Llama-3/Llama-2 up to 70B. External-family Pythia, OPT, and
Mistral robustness runs are retained in
Appendix~\ref{sec:appendix_external_gph}, but they are not used to
define the main scale or generation claims.

\paragraph{Parent-disjoint parent recovery.}
The Cond.@1 numbers in Table~\ref{tab:hierarchy_edge_depth} use
stratified $5$-fold cross-validation, which lets each parent label
appear in both the train and the test fold. To bound how much of the
recovery reflects relational generalization to unseen parents rather
than associative memory between known children and known parents, the
current protocol uses \texttt{GroupKFold} on the parent label for every
edge in the Llama/Qwen panel. The held-out parent appears
only as a retrieval candidate inside the relevant context. This is the
verified parent-disjoint result reported in
Table~\ref{tab:hierarchy_parent_disjoint} and summarized in
Table~\ref{tab:hierarchy_edge_depth}. The paper's claims use this
parent-disjoint protocol.

\paragraph{Shuffled-label control for admin1$\to$country.}
To check whether the surviving admin1$\to$country transfer reflects a
real learned relation rather than a candidate-set or fold-geometry
artifact, we run a label-shuffle control on two strong small/mid
models. For each shuffle seed (ten seeds), we replace each training
admin1's parent-country embedding with a uniformly random country
embedding drawn from the candidate pool, then refit the ridge map and
evaluate against the genuine parent. If the linear map is learning a
real admin1$\to$country relation, this should drop to chance.
For Qwen-2.5-7B the genuine accuracy ($0.211$ [$0.198, 0.225$] across
five \texttt{GroupKFold} country-partition seeds) is far above the
shuffled-label distribution (mean $0.122$, range across ten shuffle
seeds [$0.090, 0.150$]); the genuine $95\%$ lower bound exceeds the
shuffled maximum by $0.05$. For Llama-3.1-8B, the genuine accuracy
($0.167$ [$0.149, 0.185$]) is closer but still clears the shuffled
distribution: shuffled mean $0.124$, range [$0.093, 0.150$], and the
genuine $95\%$ lower bound essentially matches the shuffled maximum.
We therefore read this as clean separation for Qwen-2.5-7B and
marginal separation for Llama-3.1-8B; the shuffled-label control
collapses toward chance in both tested models, supporting the
admin1$\to$country relational claim while bounding how strong the
support is for any individual model.

\paragraph{Parent-disjoint generalization on the Qwen/Llama series.}
The leave-one-continent-out test above is intentionally harsh because
removing a continent removes a sizable fraction of the candidate
context. To isolate parent-label leakage from regional context loss,
we additionally evaluate parent-disjoint splits using
\texttt{GroupKFold} on the parent label: for each edge we hold a
group of parents out at training time and test on children whose true
parent is in the held-out group, with the candidate pool conditioned
on the relevant context (admin1$\to$country candidates within the
held-out admin1's true subregion; country$\to$subregion candidates
within the same continent; etc.). The held-out parent therefore
appears only as a within-context retrieval candidate.
Table~\ref{tab:hierarchy_parent_disjoint} reports per-model accuracy
on the original small/mid Qwen/Llama checkpoints, while
Table~\ref{tab:admin_country_split_seed_large} reports the new
large-model split-seed admin1$\to$country summaries. Admin1$\to$country
generalizes above chance across the series, with Qwen-2.5-32B/72B
strongest among the new large checkpoints. Place$\to$admin1 sits at
chance, country$\to$subregion remains below chance under strict
parent-out splits, and subregion$\to$continent is constrained by the
six-candidate parent set. The summary medians are reported in
Table~\ref{tab:hierarchy_edge_depth} as the Parent-disjoint @1
column.

\begin{table}[h]
\caption{Parent-disjoint hierarchy-edge recovery on the original
small/mid Qwen/Llama checkpoints. ``IID'' is stratified $5$-fold cross-validation
(=Cond.@1 in Table~\ref{tab:hierarchy_edge_depth}); ``Parent-out'' is
\texttt{GroupKFold} on parent labels with within-context retrieval;
``Region-out'' is leave-continent-out. Chance for the conditional
candidate set: place$\to$admin1 $0.071$, admin1$\to$country $0.112$,
country$\to$subregion $0.263$, subregion$\to$continent $0.167$.
Bold entries mark cases where the parent-disjoint accuracy clears
chance. For admin1$\to$country, the bracketed numbers are split-seed $95\%$
confidence intervals on the per-seed-mean accuracy across five
different \texttt{GroupKFold} country-partition seeds
($\{42, 7, 13, 1234, 9001\}$); each seed produces a different
partition of the $226$ countries into five disjoint held-out folds.
This estimates uncertainty over the choice of country split, not a
true bootstrap over rows. All small/mid models have lower
confidence bounds above chance ($0.112$); this is the surviving
relational claim.}
\label{tab:hierarchy_parent_disjoint}
\centering
\footnotesize
\setlength{\tabcolsep}{4pt}
\begin{tabular}{llccc}
\toprule
\textbf{Edge} & \textbf{Model} & \textbf{IID $\uparrow$} & \textbf{Parent-out $\uparrow$} & \textbf{Region-out $\uparrow$} \\
\midrule
\multirow{8}{*}{Place$\to$admin1}
 & Llama-3.1-8B   & 0.198 & 0.058 & 0.075 \\
 & Llama-3.2-3B   & 0.189 & 0.061 & 0.068 \\
 & Qwen-2.5-0.5B  & 0.098 & \textbf{0.075} & 0.075 \\
 & Qwen-2.5-1.5B  & 0.136 & \textbf{0.075} & 0.075 \\
 & Qwen-2.5-3B    & 0.136 & 0.065 & 0.067 \\
 & Qwen-2.5-7B    & 0.163 & 0.067 & 0.076 \\
 & Qwen3-4B       & 0.116 & 0.063 & 0.069 \\
 & Qwen3-8B       & 0.133 & 0.067 & 0.075 \\
\midrule
\multirow{8}{*}{Admin1$\to$country}
 & Llama-3.1-8B   & 0.796 & \textbf{0.167} \tiny{[.149, .185]} & 0.256 \\
 & Llama-3.2-3B   & 0.759 & \textbf{0.169} \tiny{[.160, .178]} & 0.206 \\
 & Qwen-2.5-0.5B  & 0.448 & \textbf{0.144} \tiny{[.132, .156]} & 0.184 \\
 & Qwen-2.5-1.5B  & 0.575 & \textbf{0.177} \tiny{[.172, .181]} & 0.223 \\
 & Qwen-2.5-3B    & 0.619 & \textbf{0.202} \tiny{[.197, .206]} & 0.247 \\
 & Qwen-2.5-7B    & 0.675 & \textbf{0.211} \tiny{[.198, .225]} & 0.219 \\
 & Qwen3-4B       & 0.554 & \textbf{0.171} \tiny{[.165, .176]} & 0.203 \\
 & Qwen3-8B       & 0.605 & \textbf{0.175} \tiny{[.169, .181]} & 0.218 \\
\midrule
\multirow{8}{*}{Country$\to$subreg.}
 & Llama-3.1-8B   & 0.841 & 0.142 & 0.296 \\
 & Llama-3.2-3B   & 0.845 & 0.137 & 0.327 \\
 & Qwen-2.5-0.5B  & 0.664 & 0.150 & 0.327 \\
 & Qwen-2.5-1.5B  & 0.726 & 0.155 & 0.270 \\
 & Qwen-2.5-3B    & 0.765 & 0.111 & 0.292 \\
 & Qwen-2.5-7B    & 0.673 & 0.119 & 0.261 \\
 & Qwen3-4B       & 0.748 & 0.142 & 0.323 \\
 & Qwen3-8B       & 0.708 & 0.133 & 0.208 \\
\midrule
\multirow{8}{*}{Subreg.$\to$continent}
 & Llama-3.1-8B   & 0.750 & 0.000 & 0.000 \\
 & Llama-3.2-3B   & 0.792 & 0.000 & 0.000 \\
 & Qwen-2.5-0.5B  & 0.875 & 0.000 & 0.000 \\
 & Qwen-2.5-1.5B  & 0.792 & 0.083 & 0.083 \\
 & Qwen-2.5-3B    & 0.750 & 0.000 & 0.000 \\
 & Qwen-2.5-7B    & 0.792 & \textbf{0.208} & \textbf{0.208} \\
 & Qwen3-4B       & 0.750 & \textbf{0.208} & \textbf{0.208} \\
 & Qwen3-8B       & 0.750 & 0.000 & 0.000 \\
\bottomrule
\end{tabular}
\end{table}

\begin{table}[t]
\caption{\small Large-model split-seed admin1$\to$country parent-disjoint
generalization. Values are per-seed means across five
\texttt{GroupKFold} country-partition seeds for the large
Qwen/Llama checkpoints. Fold-CI summarizes the distribution over all
fold accuracies and is used as an uncertainty diagnostic for the
choice of country split. Chance is $0.112$.}
\label{tab:admin_country_split_seed_large}
\centering
\footnotesize
\setlength{\tabcolsep}{4pt}
\begin{tabular}{lrrrr}
\toprule
Model & Mean $\uparrow$ $\pm$ seed s.d. $\downarrow$ & Min $\uparrow$ & Max $\uparrow$ & Fold-CI $\uparrow$ \\
\midrule
Qwen-2.5-14B & 0.147 $\pm$ 0.010 & 0.136 & 0.163 & [0.073, 0.253] \\
Qwen-2.5-32B & 0.198 $\pm$ 0.007 & 0.188 & 0.205 & [0.082, 0.378] \\
Qwen-2.5-72B & 0.199 $\pm$ 0.009 & 0.188 & 0.209 & [0.073, 0.392] \\
Qwen3-14B & 0.166 $\pm$ 0.009 & 0.152 & 0.175 & [0.068, 0.312] \\
Qwen3-32B & 0.180 $\pm$ 0.012 & 0.164 & 0.194 & [0.072, 0.335] \\
Llama-3.1-70B & 0.148 $\pm$ 0.005 & 0.140 & 0.153 & [0.048, 0.246] \\
Llama-2-70B & 0.135 $\pm$ 0.007 & 0.127 & 0.145 & [0.053, 0.230] \\
\bottomrule
\end{tabular}

\end{table}

\paragraph{Skipped versus chained ancestor recovery.}

The main text also tests whether coarse ancestors can be retrieved
through skipped maps from child residuals, rather than only by composing
adjacent maps. Table~\ref{tab:place_country_direct_composed} gives the
per-model version of the place$\to$country comparison summarized in
Table~\ref{tab:hierarchy_ancestor_depth}. SAP recovery is stronger
than the CHP path in every Qwen/Llama series checkpoint, with
positive gaps from $0.054$ to $0.137$. Large Llama checkpoints have
the strongest SAP/CHP performance, while large Qwen3 remains weaker.
This supports the interpretation that country-level information is
available in place states through skipped ancestor maps, while adjacent
hierarchy composition remains only partial.

\begin{table}[!ht]
\caption{Per-model comparison of SAP place$\to$country recovery
against a CHP place$\to$admin1$\to$country map on GPH-30K.
Numbers are final-layer context-conditioned top-1 retrieval accuracy.
The chance column is the mean conditional candidate-set chance.}
\label{tab:place_country_direct_composed}
\centering
\footnotesize
\setlength{\tabcolsep}{5pt}
\begin{tabular}{lrrrr}
\toprule
Model & SAP Cond.@1 $\uparrow$ & CHP Cond.@1 $\uparrow$ & SAP--CHP gap $\uparrow$ & Chance $\downarrow$ \\
\midrule
Qwen-2.5-0.5B & 0.448 & 0.340 & 0.108 & 0.124 \\
Qwen-2.5-1.5B & 0.575 & 0.509 & 0.066 & 0.124 \\
Qwen-2.5-3B & 0.612 & 0.538 & 0.074 & 0.124 \\
Qwen-2.5-7B & 0.649 & 0.581 & 0.068 & 0.124 \\
Qwen-2.5-14B & 0.689 & 0.635 & 0.054 & 0.124 \\
Qwen-2.5-32B & 0.675 & 0.612 & 0.063 & 0.124 \\
Qwen-2.5-72B & 0.691 & 0.632 & 0.059 & 0.124 \\
Qwen3-4B & 0.512 & 0.427 & 0.086 & 0.124 \\
Qwen3-8B & 0.560 & 0.423 & 0.136 & 0.124 \\
Qwen3-14B & 0.522 & 0.386 & 0.136 & 0.124 \\
Qwen3-32B & 0.480 & 0.352 & 0.128 & 0.124 \\
Llama-3.2-3B & 0.722 & 0.662 & 0.061 & 0.124 \\
Llama-3.1-8B & 0.777 & 0.712 & 0.065 & 0.124 \\
Llama-3.1-70B & 0.792 & 0.724 & 0.068 & 0.124 \\
Llama-2-70B & 0.786 & 0.725 & 0.061 & 0.124 \\
\bottomrule
\end{tabular}

\end{table}

\subsection{SELECTIVE SUBSPACE ERASURE FOR METRIC SPATIAL VS.\ HIERARCHICAL PLATIAL CODES}
\label{sec:appendix_subspace_erasure}

The parent-disjoint relational test in
Table~\ref{tab:hierarchy_edge_depth} shows the admin1$\to$country edge
generalizes to held-out parents within context. A natural follow-up
asks whether this surviving relational claim is genuinely separable
from the metric coordinate code or whether it is an artifact of how
strongly geographic structure dominates the residual stream. We
operationalize this with an interventional probe: fit
low-rank \emph{metric-spatial} and \emph{hierarchical-platial} subspaces from training
residuals, project place / admin1 / country residuals orthogonally to
each subspace, and re-evaluate the same probes on the projected
residuals. A random rank-matched subspace serves as a noise control.

\paragraph{Subspace fitting via iterative null-space projection.}
We use \textit{iterative null-space projection} \citep{ravfogel2020inlp}
in two flavours. The metric INLP fits a held-out lat/lon ridge probe
on $50\%$ of place residuals, takes the latitude and longitude
coefficient vectors as the next two directions to remove, projects all
residuals orthogonal to the cumulative subspace, and repeats until the
held-out coord $R^2$ drops below $0.05$ or a model-specific cap
($150$--$220$ iterations) is reached.
The resulting metric subspaces have ranks $406$, $250$, and $290$
for Qwen-2.5-7B, Qwen3-8B, and Llama-3.1-8B. The hierarchy INLP fits
a $226$-class country one-vs-rest ridge classifier in scaled space and
removes the top-$4$ right singular vectors of the weight matrix per
iteration, up to $60$ iterations or until country accuracy drops below
$0.20$. This yields rank-$240$ hierarchy subspaces, exceeding the
linear dimension needed to span a $226$-class classifier. The random
control is a Haar-uniform Gaussian subspace rank-matched to the larger
of the metric and hierarchy subspaces for each model.

\paragraph{Selective dissociation.}
Table~\ref{tab:subspace_erasure} reports the result on three models
spanning two families (Qwen-2.5-7B, Qwen3-8B, Llama-3.1-8B). Three
patterns are consistent across all three models: \textbf{(i)} INLP
metric erasure eliminates linear coordinate recovery in the final
5-fold evaluation (mean $R^2$ falls from $+0.690$--$+0.800$ to
$-0.131$--$-0.061$), but \emph{preserves country, admin1, and
admin1$\to$country parent-disjoint recovery}. Country changes by at
most $0.019$ absolute, admin1 is unchanged at three decimals, and the
parent-disjoint relational map never drops by more than $0.003$
absolute. Coarse continent accuracy does drop, which is expected
because continent is strongly collinear with latitude/longitude; the
claim concerns the surviving country/admin1 and relational readouts.
\textbf{(ii)} Rank-$240$ hierarchy erasure weakens country accuracy by
about $10$--$12\%$ relative but does not erase it, indicating that
country information is not contained in a small easily nulled linear
subspace. \textbf{(iii)} The rank-matched random subspace produces no
detectable coordinate or hierarchy degradation. We read the clean
metric-erasure result as causal evidence that the surviving
admin1$\to$country relational claim is not a downstream consequence of
linear coordinate predictability.

\paragraph{Why the reverse direction is not equally clean.}
Even the deeper rank-$240$ hierarchy INLP leaves country accuracy far
above chance ($0.507$--$0.605$) and leaves the admin1$\to$country
parent-disjoint map largely intact. The defensible claim is therefore
narrow: these country directions are not sufficient to remove the
hierarchical-platial information used by our probes and parent maps.
We do not claim that hierarchy is unremovable in principle. A cleaner
bidirectional double-dissociation would require stronger adversarial
methods such as RLACE \citep{ravfogel2022rlace} or nonlinear
ablations. The reported half-dissociation is the strongest causal
selectivity statement supported by low-rank linear erasure here.

\begin{table}[h]
\caption{Selective subspace erasure on three representative Qwen/Llama
checkpoints. ``Coord $R^2$'' is the mean of latitude and longitude
held-out $R^2$ from a 5-fold ridge probe (negative values mean worse
than predicting the mean). Cont./Subreg./Country/Admin1 are
$5$-fold probe accuracies on the same residuals. ``A1$\to$C PD'' is
admin1$\to$country parent-disjoint Cond.@1 with within-context
retrieval, mean across three \texttt{GroupKFold} country-partition
seeds. Erasure is the orthogonal projection of place, admin1, and
country residuals against the listed subspace. Bold entries highlight
the cells that show the selective dissociation: metric erasure
attenuates coordinate recovery while country, admin1, and the
admin1$\to$country relational map are largely preserved.}
\label{tab:subspace_erasure}
\centering
\footnotesize
\setlength{\tabcolsep}{4pt}
\begin{tabular}{llcccccc}
\toprule
\textbf{Model} & \textbf{Erasure (rank)} & \textbf{Coord $R^2 \uparrow$} & \textbf{Cont. $\uparrow$} & \textbf{Subreg. $\uparrow$} & \textbf{Country $\uparrow$} & \textbf{Admin1 $\uparrow$} & \textbf{A1$\to$C PD $\uparrow$} \\
\midrule
\multirow{4}{*}{Qwen-2.5-7B}
 & none                       & $+0.735$ & 0.854 & 0.760 & 0.581 & 0.224 & 0.208 \\
 & INLP-metric ($k{=}406$)    & $-0.061$ & 0.614 & 0.705 & 0.562 & 0.224 & 0.219 \\
 & INLP-hier ($k{=}240$)      & $+0.649$ & 0.839 & 0.730 & 0.519 & 0.209 & 0.217 \\
 & random ($k{=}406$)         & $+0.734$ & 0.853 & 0.757 & 0.576 & 0.221 & 0.211 \\
\midrule
\multirow{4}{*}{Qwen3-8B}
 & none                       & $+0.690$ & 0.838 & 0.740 & 0.574 & 0.216 & 0.174 \\
 & INLP-metric ($k{=}250$)    & $-0.131$ & 0.623 & 0.706 & 0.563 & 0.216 & 0.171 \\
 & INLP-hier ($k{=}240$)      & $+0.607$ & 0.823 & 0.704 & 0.507 & 0.209 & 0.179 \\
 & random ($k{=}250$)         & $+0.689$ & 0.838 & 0.739 & 0.572 & 0.216 & 0.177 \\
\midrule
\multirow{4}{*}{Llama-3.1-8B}
 & none                       & $+0.800$ & 0.895 & 0.830 & 0.673 & 0.259 & 0.153 \\
 & INLP-metric ($k{=}290$)    & $-0.073$ & 0.717 & 0.805 & 0.672 & 0.259 & 0.172 \\
 & INLP-hier ($k{=}240$)      & $+0.754$ & 0.890 & 0.812 & 0.605 & 0.248 & 0.147 \\
 & random ($k{=}290$)         & $+0.798$ & 0.895 & 0.829 & 0.673 & 0.260 & 0.153 \\
\bottomrule
\end{tabular}
\end{table}

\subsection{RANK SEPARATES COARSE AND FINE HIERARCHY EDGES}
\label{sec:linear_hierarchy}

The edge-recovery setup also lets us ask whether all hierarchy edges
use the same amount of linear capacity. At the final layer, we repeat
the parent-conditioned recovery with rank-constrained maps
($r\in\{8,32,128,256\}$). Table~\ref{tab:hierarchy_rank_sweep}
reports large-model chance-normalized conditional retrieval. The sweep
separates coarse and fine structure: place$\to$admin1 remains hard
even at rank $256$ ($0.004\to0.100$), while admin1$\to$country
improves strongly ($0.169\to0.669$), place$\to$country improves
($0.272\to0.645$), and coarser continent/subregion ancestors become
strong at moderate rank. The subregion$\to$continent edge is already
high at rank $8$ because it has only six continent candidates, so we
treat it as a small-candidate-set ceiling rather than as the main
rank-discriminative evidence. The rank profile is stable with scale:
higher rank helps middle and coarse hierarchy edges strongly, but fine
local administrative assignment remains difficult.

\begin{table}[h]
\vspace{-1em}
\caption{\small Rank sweep for final-layer parent-conditioned hierarchy
recovery on the large Qwen/Llama checkpoints. Entries are median
chance-normalized conditional retrieval across the 14B--72B/70B
subset.}
\label{tab:hierarchy_rank_sweep}
\centering
\footnotesize
\setlength{\tabcolsep}{4pt}
\begin{tabular}{lrrrr}
\toprule
Edge & $r=8$ $\uparrow$ & $r=32$ $\uparrow$ & $r=128$ $\uparrow$ & $r=256$ $\uparrow$ \\
\midrule
Place$\to$admin1 & 0.004 & 0.026 & 0.064 & 0.100 \\
Admin1$\to$country & 0.169 & 0.336 & 0.579 & 0.669 \\
Country$\to$subreg. & 0.099 & 0.369 & 0.610 & 0.640 \\
Subreg.$\to$cont. & 0.650 & 0.700 & 0.700 & 0.700 \\
Place$\to$country & 0.272 & 0.405 & 0.578 & 0.645 \\
Place$\to$subreg. & 0.327 & 0.623 & 0.753 & 0.783 \\
Place$\to$cont. & 0.629 & 0.765 & 0.838 & 0.849 \\
Admin1$\to$subreg. & 0.166 & 0.543 & 0.792 & 0.826 \\
Admin1$\to$cont. & 0.580 & 0.775 & 0.866 & 0.888 \\
Country$\to$cont. & 0.538 & 0.798 & 0.851 & 0.857 \\
\bottomrule
\end{tabular}

\vspace{-1em}
\end{table}

\clearpage
\section{ADDITIONAL ANALYSES ADDED DURING THE DISCUSSION PERIOD}
\label{sec:appendix_rebuttal}
Unless stated otherwise, the analyses in this section re-extract final-layer (and, where stated, layer-wise)
bare-prompt residuals for all fifteen checkpoints of Table~\ref{tab:large_hierarchy}
(Qwen-2.5 0.5B--72B, Qwen3 4B--32B, Llama-3.2-3B, Llama-3.1-8B/70B, Llama-2-70B); checkpoints that
exceed GPU memory are run one decoder block at a time over all prompts, which gives the same
states as a full forward pass. The re-extraction
reproduces Table~\ref{tab:large_hierarchy} (maximum absolute difference 0.001 [0.000, 0.001]), the
large-sample $\Delta$ of Table~\ref{tab:large_tree_geometry} and the admin1$\to$country
parent-disjoint accuracies to within 0.002. Ranges are medians [min, max] over these
checkpoints unless stated otherwise.

\subsection{GEOGRAPHIC BREAKDOWN}
\label{sec:appendix_geo_breakdown}

Table~\ref{tab:geo_coverage} reports how many places and classes per continent survive the
minimum-count filters of the label probes (Appendix~\ref{sec:appendix_probe_protocol}).
Table~\ref{tab:geo_accuracy} reports per-continent accuracy for the filtered probes, Cohen's
$\kappa$ (which corrects for very different majority baselines), the median coordinate error of
the global coordinate probe, and context-conditioned parent retrieval, which uses all locations.
Without the filters (all 226 countries and all 3,624 admin1 units, same pipeline), country accuracy
is 0.589 [0.429, 0.663] and admin1 accuracy 0.153 [0.105, 0.173]. Places in countries with fewer than 20 GPH-30K places are barely
recoverable even by class-free parent retrieval (place$\to$country Cond.@1 0.139 [0.081, 0.175] against a chance of
0.102, versus 0.657 [0.454, 0.802] for the other countries), so the filter mainly removes places that every readout
represents poorly; we report this sparse tail as a coverage limit of both the models and the benchmark.

\begin{table}[h]
\caption{GPH-30K coverage per continent before and after the minimum-count filters
(country probe: classes with $\ge20$ places; admin1 probe: $\ge10$). Model independent.}
\label{tab:geo_coverage}
\centering\footnotesize\setlength{\tabcolsep}{4pt}
\begin{tabular}{lrrrrrr}
\toprule
Continent & Places & Countries & Admin1 & Country probe (places / classes) & Admin1 probe (places / classes) & Majority \\
\midrule
Africa & 4,787 & 57 & 800 & 4,711 / 49 & 2,247 / 128 & 0.064 \\
Asia & 10,153 & 50 & 933 & 10,102 / 46 & 7,937 / 244 & 0.226 \\
Europe & 8,013 & 50 & 1,009 & 7,943 / 40 & 5,943 / 197 & 0.091 \\
North America & 3,552 & 34 & 467 & 3,412 / 17 & 2,584 / 78 & 0.465 \\
Oceania & 780 & 22 & 177 & 646 / 5 & 510 / 9 & 0.513 \\
South America & 2,715 & 13 & 238 & 2,690 / 11 & 2,133 / 72 & 0.504 \\
\bottomrule
\end{tabular}
\end{table}
\begin{table}[h]
\caption{Per-continent accuracy, median over the 15 re-extracted checkpoints. Country and
admin1 use the filtered probes of Table~\ref{tab:large_hierarchy}; $\kappa$ is Cohen's kappa of
the country probe; coordinate error is the haversine distance of the coordinate-probe prediction;
the last two columns are context-conditioned parent retrieval over all admin1 units and all places
(chance in parentheses).}
\label{tab:geo_accuracy}
\centering\footnotesize\setlength{\tabcolsep}{3.5pt}
\begin{tabular}{lcccccc}
\toprule
Continent & Country & $\kappa$ & Admin1 & Coord.\ err.\ (km) & Admin1$\to$country & Place$\to$admin1 \\
\midrule
Africa & 0.240 & 0.218 & 0.057 & 1,905 & 0.566 (0.094) & 0.089 (0.083) \\
Asia & 0.704 & 0.668 & 0.225 & 1,316 & 0.781 (0.099) & 0.149 (0.056) \\
Europe & 0.679 & 0.665 & 0.327 & 968 & 0.779 (0.139) & 0.200 (0.093) \\
North America & 0.650 & 0.497 & 0.243 & 2,001 & 0.587 (0.095) & 0.181 (0.054) \\
Oceania & 0.452 & 0.095 & 0.225 & 6,722 & 0.525 (0.202) & 0.253 (0.119) \\
South America & 0.586 & 0.424 & 0.146 & 1,775 & 0.416 (0.077) & 0.104 (0.046) \\
\bottomrule
\end{tabular}
\end{table}

\paragraph{Structure of admin1 errors.}
Among wrong predictions of the filtered admin1 probe (728 classes), 0.545 [0.393, 0.620] fall inside the true
country and 0.685 [0.538, 0.745] inside the true subregion (uniform guessing: 0.007 [0.007, 0.007]). Same-country errors lie a median
532 [495, 640]\,km from the true unit, closer than a random admin1 unit of the same country (750 [699, 884]\,km); all errors
lie 1017 [810, 1736]\,km from the true unit versus 7681 [7589, 7808]\,km for a random unit. Top-5 admin1 accuracy is 0.507 [0.373, 0.568], and
admin1 accuracy is 0.294 [0.233, 0.315] when the country is predicted correctly versus 0.083 [0.064, 0.096] when it is not. The
place$\to$admin1 Global@1 retrieval errors show the same structure (0.459 [0.273, 0.608] inside the true country,
median 1133 [684, 2285]\,km versus 7481 [7416, 7574]\,km at random). Admin1 knowledge is therefore coarse but geographically
coherent.

\subsection{NAME CUES}
\label{sec:appendix_name_cues}
\textbf{Spelling-only baseline.} A multinomial logistic classifier over TF-IDF character
1--4-grams of the place name alone (no language model; same five folds) predicts the country of
43.7\% of GPH-30K places; the unfiltered LLM country probe reaches 0.589 [0.429, 0.663].
\textbf{Cue-consistent versus misleading spellings.} Where the spelling classifier is correct
($n=13104$), LLM accuracy is 0.899 [0.769, 0.934]; where it is wrong with low confidence ($n=16043$), 0.353 [0.170, 0.461]; where it is wrong
with confidence $\ge0.5$ ($n=853$, e.g., Spanish-derived names in the United States), 0.257 [0.077, 0.397]. In a
logistic regression of LLM correctness, the standardized coefficients of spelling-cue correctness
and log population are 1.31 [1.25, 1.36] and 0.69 [0.65, 0.71].
\textbf{Diacritic removal.} For the 6740 places whose GeoNames name carries diacritics, the same
probe applied to the ASCII spelling of the same place lowers country accuracy from 0.613 to 0.516
(0.113 of places flip from correct to wrong, 0.022 the other way).
\textbf{Romanized names.} Places in 56 countries with a non-Latin native script are not harder
overall (0.634 versus 0.562 for Latin-script countries) and slightly harder within Asia (0.690 versus 0.728); their romanization
conventions are themselves country-specific (spelling-only baseline 0.571 versus 0.357).
\textbf{Names containing other place names.} Because duplicated names are removed, such cases are
rare. The 62 places whose name contains another admin1 unit of the same country (e.g., Kansas
City$\to$Kansas, Ecatepec de Morelos$\to$Morelos) have admin1 accuracy 0.078 versus 0.229 for names without
any overlap, with country accuracy not lowered (0.694 versus 0.605); the 37 places containing another
country's name (Benin City, Armenia in Colombia) have country accuracy 0.457. Helpful overlaps do not
help: the 1,120 places containing their own admin1 name have admin1 accuracy 0.222, and the 17 containing
their own country's name (12 in the country probe) have country accuracy 0.250.
On HGCD, removing every pair whose names share a token, or partialling out character n-gram name
similarity as a third distance matrix, changes the all-pairs $\Delta r$ by at most 0.011 and no
sign in any of the 17 checkpoints.

\subsection{$\Delta$ NOISE FLOOR}
\label{sec:appendix_noise_floor}

Using the exact protocol of Table~\ref{tab:large_tree_geometry} (5,000 stratified locations,
one million pairs), we (i) resample the 5,000 locations with replacement 300--500 times (the same
resamples for every model; self-pairs created by duplicates are dropped), (ii) shuffle embedding rows
across locations 200 times to obtain a null distribution, and (iii) recompute $\Delta$ on 20 random
splits into two disjoint location halves. Table~\ref{tab:noise_floor} shows that the null has a
95\% $|\Delta|$ bound of 0.021--0.027 in every model. Across the joint resamples, every Qwen-2.5
checkpoint is more spatial than every Llama checkpoint in 100\% of resamples, and the Qwen-2.5 mean is
more spatial than the Qwen3 mean in 100\%; Qwen3-32B is itself spatial-leaning. On the 15 point
estimates (published and re-extracted alike), an exact permutation test of family labels gives
$p=1/6435$ for the seven Qwen-2.5 models being the most spatial and $p=1/330$ for Qwen-2.5 versus
Llama.

\begin{table}[h]
\caption{Location-bootstrap intervals, permutation-null bound and split-half sign stability of
the large-sample $\Delta=r_{P|S}-r_{S|P}$.}
\label{tab:noise_floor}
\centering\footnotesize\setlength{\tabcolsep}{4pt}
\begin{tabular}{lrcccc}
\toprule
Model & $\Delta$ & 95\% bootstrap CI & $P(\Delta<0)$ & Null $95\%$ $|\Delta|$ & Split-half same sign \\
\midrule
Qwen-2.5-0.5B & $-0.051$ & $[-0.076, -0.027]$ & 1.00 & 0.023 & 1.00 \\
Qwen-2.5-1.5B & $-0.042$ & $[-0.064, -0.018]$ & 1.00 & 0.021 & 1.00 \\
Qwen-2.5-3B & $-0.048$ & $[-0.070, -0.023]$ & 1.00 & 0.023 & 1.00 \\
Qwen-2.5-7B & $-0.044$ & $[-0.064, -0.023]$ & 1.00 & 0.022 & 1.00 \\
Qwen-2.5-14B & $-0.065$ & $[-0.088, -0.043]$ & 1.00 & 0.024 & 1.00 \\
Qwen-2.5-32B & $-0.090$ & $[-0.110, -0.066]$ & 1.00 & 0.023 & 1.00 \\
Qwen-2.5-72B & $-0.066$ & $[-0.084, -0.042]$ & 1.00 & 0.021 & 1.00 \\
Qwen3-4B & $+0.004$ & $[-0.016, +0.028]$ & 0.35 & 0.023 & 0.20 \\
Qwen3-8B & $+0.004$ & $[-0.019, +0.028]$ & 0.34 & 0.027 & 0.30 \\
Qwen3-14B & $+0.031$ & $[+0.007, +0.051]$ & 0.01 & 0.025 & 1.00 \\
Qwen3-32B & $-0.030$ & $[-0.053, -0.010]$ & 1.00 & 0.024 & 1.00 \\
Llama-3.2-3B & $+0.038$ & $[+0.014, +0.061]$ & 0.00 & 0.024 & 1.00 \\
Llama-3.1-8B & $+0.005$ & $[-0.018, +0.029]$ & 0.28 & 0.025 & 0.35 \\
Llama-3.1-70B & $+0.016$ & $[-0.007, +0.038]$ & 0.08 & 0.021 & 0.80 \\
Llama-2-70B & $+0.070$ & $[+0.044, +0.091]$ & 0.00 & 0.022 & 1.00 \\
\bottomrule
\end{tabular}
\end{table}

\subsection{CORPUS VERSUS TRANSFORMER CONTRIBUTIONS}
\label{sec:appendix_corpus_vs_transformer}

\textbf{Variance partition.} With the protocol of
Appendix~\ref{sec:appendix_cooc_mediation} (1,500 locations, 500K pairs, rank regression),
spatial and platial distance together explain $R^2=0.011 [0.001, 0.047]$ of final-layer pairwise distance; the PPMI
corpus distance adds a unique $R^2$ of at most 0.001; adding it reduces the unique spatial term by at
most 0.7\%, while 0.38 [-12.13, 0.98] of the (already small) unique platial term is shared with it. Pairwise
geometry carries little of the geographic signal, so on the corpus question the location-level probes
below are more informative.
\textbf{Static-embedding baseline.} The cleanest separation of corpus statistics from transformer
computation compares each model's residual stream with its own static input-token embedding of the
same name (mean over the name's tokens): this representation is learned from the corpus but receives
no transformer computation. It decodes latitude/longitude with $R^2=0.321 [0.318, 0.335]$ and country with accuracy 0.265 [0.250, 0.282],
nearly identical across models, whereas the final-layer residuals reach 0.735 [0.510, 0.812] and 0.599 [0.436, 0.675] on the same
probes. Transformer computation therefore supplies 0.56 [0.37, 0.60] of the decodable coordinate variance.

\subsection{TWO-SIDED ERASURE}
\label{sec:appendix_leace}

Places are split 50/50 within each country. LEACE erasers \citep{belrose2023leace} are fit on
the first half in standardized coordinates, for the 226-way country one-hot (rank 224) and for
(latitude, longitude) (rank 2); a Haar-random projection of rank 224 is the control. All probes are
then trained and evaluated by five-fold cross-validation on the second half only. The
within-country target is latitude/longitude minus the country mean (countries with $\ge10$ places in
the evaluation half). Country identity alone predicts latitude/longitude with $R^2=0.981$ (admin1
identity: 0.999), so removing country identity must remove most raw coordinate variance; the
within-country code is the informative reverse test.

\begin{table}[h]
\caption{Held-out readouts after erasure fit on disjoint places. C: country accuracy
(majority 0.077); xy: coordinate $R^2$; w-xy: within-country coordinate $R^2$.}
\label{tab:leace}
\centering\footnotesize\setlength{\tabcolsep}{3pt}
\begin{tabular}{l ccc ccc ccc ccc}
\toprule
 & \multicolumn{3}{c}{None} & \multicolumn{3}{c}{LEACE country} & \multicolumn{3}{c}{LEACE coordinates} & \multicolumn{3}{c}{Random (rank 224)} \\
\cmidrule(lr){2-4}\cmidrule(lr){5-7}\cmidrule(lr){8-10}\cmidrule(lr){11-13}
Model & C & xy & w-xy & C & xy & w-xy & C & xy & w-xy & C & xy & w-xy \\
\midrule
Qwen-2.5-0.5B & 0.436 & 0.500 & 0.049 & 0.092 & -0.011 & 0.015 & 0.426 & -0.006 & 0.046 & 0.435 & 0.495 & 0.048 \\
Qwen-2.5-1.5B & 0.521 & 0.639 & 0.147 & 0.115 & 0.001 & 0.111 & 0.518 & 0.016 & 0.143 & 0.519 & 0.636 & 0.142 \\
Qwen-2.5-3B & 0.550 & 0.693 & 0.205 & 0.125 & 0.003 & 0.171 & 0.547 & 0.018 & 0.200 & 0.550 & 0.691 & 0.199 \\
Qwen-2.5-7B & 0.580 & 0.730 & 0.280 & 0.140 & 0.063 & 0.261 & 0.574 & 0.070 & 0.276 & 0.581 & 0.728 & 0.277 \\
Qwen-2.5-14B & 0.622 & 0.764 & 0.339 & 0.155 & 0.075 & 0.324 & 0.616 & 0.081 & 0.334 & 0.620 & 0.763 & 0.335 \\
Qwen-2.5-32B & 0.611 & 0.761 & 0.331 & 0.156 & 0.087 & 0.317 & 0.607 & 0.094 & 0.326 & 0.611 & 0.760 & 0.328 \\
Qwen-2.5-72B & 0.624 & 0.779 & 0.369 & 0.167 & 0.138 & 0.364 & 0.620 & 0.135 & 0.363 & 0.624 & 0.779 & 0.368 \\
Qwen3-4B & 0.530 & 0.619 & 0.147 & 0.116 & 0.003 & 0.118 & 0.523 & 0.024 & 0.143 & 0.529 & 0.615 & 0.142 \\
Qwen3-8B & 0.569 & 0.687 & 0.230 & 0.134 & 0.061 & 0.212 & 0.563 & 0.079 & 0.225 & 0.568 & 0.685 & 0.226 \\
Qwen3-14B & 0.589 & 0.720 & 0.275 & 0.150 & 0.083 & 0.258 & 0.582 & 0.093 & 0.270 & 0.590 & 0.719 & 0.273 \\
Qwen3-32B & 0.599 & 0.732 & 0.286 & 0.155 & 0.084 & 0.269 & 0.595 & 0.094 & 0.280 & 0.600 & 0.731 & 0.284 \\
Llama-3.2-3B & 0.630 & 0.763 & 0.290 & 0.143 & 0.043 & 0.266 & 0.626 & 0.053 & 0.286 & 0.632 & 0.762 & 0.286 \\
Llama-3.1-8B & 0.670 & 0.794 & 0.342 & 0.154 & 0.063 & 0.330 & 0.668 & 0.068 & 0.336 & 0.671 & 0.793 & 0.337 \\
Llama-3.1-70B & 0.675 & 0.804 & 0.383 & 0.176 & 0.124 & 0.379 & 0.671 & 0.122 & 0.378 & 0.674 & 0.804 & 0.382 \\
Llama-2-70B & 0.676 & 0.796 & 0.364 & 0.166 & 0.125 & 0.359 & 0.674 & 0.125 & 0.360 & 0.675 & 0.795 & 0.364 \\
\bottomrule
\end{tabular}
\end{table}

\subsection{INFORMATION VERSUS LABEL PREDICTION}
\label{sec:appendix_matched_depth}
\begin{figure}[h]
\centering
\includegraphics[width=\linewidth]{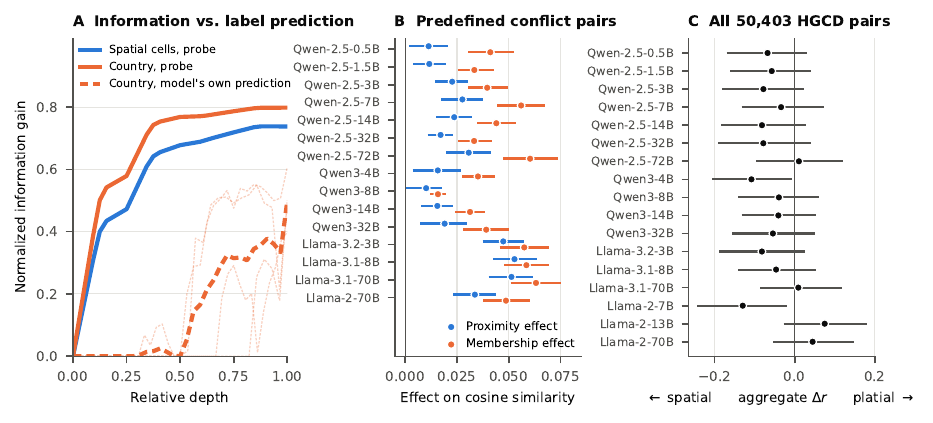}
\caption{Analyses added for Figure~\ref{fig:hgcd_conflict}. \textbf{(A)} Information versus label
prediction on GPH-30K (29,504 places, prompt ``The city of X is located in''), all scored by
normalized information gain: trained probes for coordinate cells ($K=168$) and for country (168
classes), and the model's own country-label prediction over the countries' name tokens (thin lines
per model; values below zero drawn at zero). Means over Qwen-2.5-7B, Qwen3-8B, Llama-3.2-3B and
Llama-3.1-8B. \textbf{(B)} Controlled test at the anchor cities of the predefined cross-border
conflict pairs: proximity effect (near minus far at fixed membership) and membership effect (same
minus other country at fixed distance band), 95\% pair-bootstrap intervals
(Appendix~\ref{sec:appendix_hgcd_conflict}). \textbf{(C)} Aggregate $\Delta r$ over all 50,403
location pairs with 95\% location-bootstrap intervals.}
\label{fig:hgcd_rebuttal}
\end{figure}

Figure~\ref{fig:hgcd_conflict}A contrasts two quantities: when geographic information becomes
linearly available in the residual stream, and when the model's own country-label prediction forms.
\textbf{Label prediction} applies the model's final norm and unembedding to each layer's last-token
state under ``The city of X is located in'' and restricts the output to the first tokens of the 226
country names (209 classes, since some names share a first token). \textbf{Information} is read by
the same probe family for every target (multinomial logistic regression on train-fit
standardization and PCA-128, $L_2$ chosen by inner validation; ridge for coordinates). Every
curve is scored by top-1 accuracy and normalized information gain
$\mathrm{NIG}=1-\mathrm{CE}/\mathrm{CE}_{\text{prior}}$, where $\mathrm{CE}_{\text{prior}}$ is the
cross-entropy of the class frequencies. Spatial targets are $k$-means cells on the unit sphere
whose number matches the platial class count. Places: the 29,504 GPH-30K places in countries with
$\ge20$ places, five folds. Table~\ref{tab:info_vs_pred} uses one prompt for every column;
Table~\ref{tab:matched_depth} repeats the probe comparison on bare prompts at three levels and on
HGCD. Both tables list the first sampled relative depth at which a curve reaches 90\% of its
maximum.

\begin{table}[h]
\caption{Information versus label prediction on GPH-30K under one prompt (``The city of X is
located in''). Columns 2--4: trained probes; columns 5--7: the model's own country-label
prediction. Emergence = first sampled relative depth reaching 90\% of the curve maximum.}
\label{tab:info_vs_pred}
\centering\footnotesize\setlength{\tabcolsep}{4pt}
\begin{tabular}{lcccccc}
\toprule
 & \multicolumn{3}{c}{Probe emergence} & \multicolumn{3}{c}{Own country prediction} \\
\cmidrule(lr){2-4}\cmidrule(lr){5-7}
Model & Coord.\ $R^2$ & Cells $K{=}168$ & Country & Emergence & NIG at depth 0.5 & Max NIG (depth) \\
\midrule
Qwen-2.5-7B & 0.36 & 0.36 & 0.36 & 1.00 & $-0.46$ & 0.50 (1.00) \\
Qwen3-8B & 0.39 & 0.75 & 0.39 & 1.00 & $-0.20$ & 0.40 (1.00) \\
Llama-3.2-3B & 0.36 & 0.50 & 0.36 & 0.86 & $-0.02$ & 0.55 (0.86) \\
Llama-3.1-8B & 0.38 & 0.50 & 0.38 & 1.00 & $-0.26$ & 0.61 (1.00) \\
\bottomrule
\end{tabular}
\end{table}

The country probe's NIG exceeds that of the matched cells at every depth after the input layer
in all four models (by 0.05--0.12), and on bare prompts the coordinate, cell and country probes
reach their plateau at the same depth. On GPH-30K, platial information is therefore available as
early as spatial information (on the 318-place HGCD set, Table~\ref{tab:matched_depth}, the two probe
curves differ by a mean $|$NIG$|$ of 0.02--0.04 and the country curve plateaus later in the two Llama
models), while the model's own country prediction peaks late (at full layer resolution its NIG
reaches 90\% of its maximum at 0.68--1.00 relative depth).
Table~\ref{tab:pred_hgcd} rescores the Figure~\ref{fig:hgcd_conflict}A panel (HGCD, the same four models and
prompt) with NIG: the label prediction again rises late in three models, and earlier in Mistral-7B.
Across all eight runs, NIG never places the rise more than 0.03 earlier than accuracy does, so the
late rise is not a property of the metric.

\begin{table}[h]
\caption{The Figure~\ref{fig:hgcd_conflict}A panel rescored with NIG: the model's own country-label prediction
on HGCD (318 places, prompt ``The city of X is located in''; classes are the first tokens of the 69
country names).}
\label{tab:pred_hgcd}
\centering\footnotesize\setlength{\tabcolsep}{4pt}
\begin{tabular}{lcccc}
\toprule
Model & NIG at depth 0.5 & Emergence (NIG) & Emergence (accuracy) & Max NIG (depth) \\
\midrule
Qwen-2.5-7B & $-0.22$ & 0.86 & 0.86 & 0.53 (1.00) \\
Llama-3.1-8B & $-0.22$ & 0.72 & 0.72 & 0.64 (0.94) \\
Llama-2-7B & $-0.20$ & 0.84 & 0.75 & 0.62 (0.91) \\
Mistral-7B & $+0.37$ & 0.59 & 0.62 & 0.60 (0.75) \\
\bottomrule
\end{tabular}
\end{table}

\begin{table}[h]
\caption{Emergence depth (first sampled relative depth reaching 90\% of the curve maximum)
under matched readouts. Spatial: coordinate ridge $R^2$ and NIG of $K$-cell classification;
platial: NIG of continent / subregion / country classification.}
\label{tab:matched_depth}
\centering\footnotesize\setlength{\tabcolsep}{0.5pt}
\begin{tabular}{llcccccccc}
\toprule
Data & Model & Coord.\ $R^2$ & Cells $K{=}6$ & Continent & Cells $K{=}24$ & Subregion & Cells $K{=}168$ & Country & Mean $|$gap$|$ \\
\midrule
GPH-30K & Qwen-2.5-7B & 0.36 & 0.36 & 0.36 & 0.36 & 0.25 & 0.36 & 0.36 & 0.081 \\
GPH-30K & Qwen3-8B & 0.39 & 0.39 & 0.39 & 0.39 & 0.25 & 0.39 & 0.39 & 0.080 \\
GPH-30K & Llama-3.2-3B & 0.25 & 0.25 & 0.25 & 0.25 & 0.25 & 0.25 & 0.25 & 0.084 \\
GPH-30K & Llama-3.1-8B & 0.25 & 0.25 & 0.25 & 0.25 & 0.25 & 0.25 & 0.25 & 0.084 \\
HGCD & Qwen-2.5-7B & 0.86 & -- & -- & -- & -- & 0.86$^\dagger$ & 0.86$^\dagger$ & 0.024 \\
HGCD & Llama-3.1-8B & 0.53 & -- & -- & -- & -- & 0.22$^\dagger$ & 0.53$^\dagger$ & 0.026 \\
HGCD & Llama-2-7B & 0.47 & -- & -- & -- & -- & 0.31$^\dagger$ & 0.50$^\dagger$ & 0.028 \\
HGCD & Mistral-7B & 0.53 & -- & -- & -- & -- & 0.22$^\dagger$ & 0.22$^\dagger$ & 0.040 \\
\bottomrule
\end{tabular}
\vspace{2pt}
\parbox{\linewidth}{\scriptsize\raggedright
$^\dagger$HGCD: countries with $\ge3$ of the 318 locations (260 places); cells matched to that class count. Mean $|$gap$|$: mean absolute NIG difference between the country and the matched-cell curve over all sampled depths.}
\end{table}

\subsection{HGCD COMPOSITION AND CONFLICT-PAIR TEST}
\label{sec:appendix_hgcd_conflict}
\textbf{Composition.} HGCD is organized by pair type rather than defined by distance
thresholds (25 of the 95 twin-city pairs are more than 10\,km apart). Its 178 pairs are: 95 international twin cities (93 cross-border; median 4.2\,km, range
0--51\,km), 24 enclave/exclave pairs (18 cross-border, median 9.9\,km; 6 enclave-to-own-capital,
median 528\,km), 23 divided domestic city pairs (22 split by a state border; median 3.0\,km), and 36
controls (6 close/same, 10 far/same, 10 far/different, 10 close/different-not-twin). They cover 318
cities in 69 countries. Coordinates are city centres: of the 260 locations that match a GeoNames
populated place of at least 5,000 people by name and country, 254 lie a median 0.4\,km from the
GeoNames entry (188 within 1\,km, all within 14\,km); the other 6 match a same-name place elsewhere. Most
of the 58 unmatched locations are small border towns (e.g., Derby Line, Coutts, Naco).
\textbf{Which pairs enter $\Delta r$.} The conflict-set $\Delta r$ of Table~\ref{tab:hgcd_conflict_geometry}
uses all $\binom{318}{2}=50{,}403$ location pairs, of which the predefined pairs are 0.35\%.
\textbf{Controlled conflict test.} For each of the 69 predefined cross-border pairs closer than
60\,km whose countries are in GPH-30K (117 anchor cities), we compare the anchor's bare-prompt state with
GPH-30K places in four cells: near ($<60$\,km) or far (300--1,500\,km), in the anchor's country or in
another country; places whose names share a token with the anchor or its partner are dropped. The
proximity effect is the near-minus-far cosine similarity at fixed membership, the membership effect
is same-minus-other country at fixed distance band, and the conflict margin compares the near foreign
cell with the far same-country cell. Intervals bootstrap over pairs.

\begin{table}[h]
\caption{Controlled test at the anchor cities of predefined HGCD conflict pairs (2,000 pair-level bootstrap resamples).
Positive margin: the near foreign place is closer than the far compatriot (spatial view wins).}
\label{tab:hgcd_conflict_pairs}
\centering\footnotesize\setlength{\tabcolsep}{3.5pt}
\begin{tabular}{lccc}
\toprule
Model & Proximity effect & Membership effect & Conflict margin \\
\midrule
Qwen-2.5-0.5B & $+0.011$ $[+0.002, +0.020]$ & $+0.041$ $[+0.030, +0.052]$ & $-0.030$ $[-0.045, -0.016]$ \\
Qwen-2.5-1.5B & $+0.012$ $[+0.004, +0.020]$ & $+0.033$ $[+0.025, +0.043]$ & $-0.022$ $[-0.035, -0.010]$ \\
Qwen-2.5-3B & $+0.023$ $[+0.014, +0.030]$ & $+0.040$ $[+0.030, +0.049]$ & $-0.017$ $[-0.031, -0.003]$ \\
Qwen-2.5-7B & $+0.028$ $[+0.017, +0.037]$ & $+0.056$ $[+0.045, +0.068]$ & $-0.028$ $[-0.046, -0.012]$ \\
Qwen-2.5-14B & $+0.024$ $[+0.015, +0.032]$ & $+0.044$ $[+0.035, +0.054]$ & $-0.020$ $[-0.034, -0.007]$ \\
Qwen-2.5-32B & $+0.017$ $[+0.011, +0.023]$ & $+0.033$ $[+0.026, +0.042]$ & $-0.016$ $[-0.027, -0.006]$ \\
Qwen-2.5-72B & $+0.031$ $[+0.020, +0.041]$ & $+0.060$ $[+0.047, +0.074]$ & $-0.030$ $[-0.046, -0.013]$ \\
Qwen3-4B & $+0.016$ $[+0.004, +0.027]$ & $+0.035$ $[+0.028, +0.044]$ & $-0.019$ $[-0.035, -0.006]$ \\
Qwen3-8B & $+0.010$ $[+0.001, +0.018]$ & $+0.016$ $[+0.012, +0.020]$ & $-0.006$ $[-0.016, +0.003]$ \\
Qwen3-14B & $+0.016$ $[+0.008, +0.023]$ & $+0.031$ $[+0.024, +0.038]$ & $-0.016$ $[-0.026, -0.005]$ \\
Qwen3-32B & $+0.019$ $[+0.007, +0.030]$ & $+0.039$ $[+0.028, +0.050]$ & $-0.020$ $[-0.033, -0.007]$ \\
Llama-3.2-3B & $+0.047$ $[+0.037, +0.058]$ & $+0.057$ $[+0.046, +0.070]$ & $-0.010$ $[-0.025, +0.005]$ \\
Llama-3.1-8B & $+0.053$ $[+0.042, +0.063]$ & $+0.059$ $[+0.048, +0.070]$ & $-0.006$ $[-0.021, +0.009]$ \\
Llama-3.1-70B & $+0.051$ $[+0.040, +0.062]$ & $+0.063$ $[+0.051, +0.075]$ & $-0.012$ $[-0.028, +0.004]$ \\
Llama-2-70B & $+0.034$ $[+0.023, +0.044]$ & $+0.049$ $[+0.038, +0.060]$ & $-0.015$ $[-0.029, -0.002]$ \\
\bottomrule
\end{tabular}
\end{table}

The membership effect exceeds the proximity effect in all 15 checkpoints (significantly in 11, the
number of negative conflict margins whose interval excludes zero), and in all 45
checkpoint$\times$band cells when two alternative distance bands are used and character n-gram name
similarity is added as a per-anchor covariate. Within HGCD alone (all 17 checkpoints, including the
70B/72B models), anchored triplets that pit a predefined near cross-border partner against every
same-country HGCD city more than 100\,km away give a spatial win rate of 0.43--0.56, and 16 of 17
bootstrap intervals contain 0.5, after excluding the 17 of 117 groups whose names share a token
(identical names give identical states; with them, 0.49--0.60). Border conflicts are therefore not
resolved by metric proximity alone. Restricted to the 178 predefined pairs, $\Delta r$ is negative in
all 17 checkpoints (4 intervals exclude zero), partly because of the 26 pairs whose names share a token
(17 identical); without them it is positive in 9 of 17, while the Qwen3 checkpoints stay
spatial-leaning. The aggregate $\Delta r$ weights all 50,403 pairs, most of which are not conflicts,
so it answers a different question from these pair-level tests.

\end{document}